\pdfoutput=1

\documentclass{article}
\usepackage{iclr2027_conference,times}
\usepackage{iftex}\ifXeTeX\usepackage[T1]{fontenc}\fi

\providecommand{\R}{\mathbb{R}}
\providecommand{\argmin}{\mathop{\mathrm{argmin}}}

\usepackage{xcolor}
\definecolor{citeblue}{HTML}{1F63A8}
\definecolor{refred}{HTML}{B03A2E}
\usepackage[colorlinks=true,citecolor=citeblue,linkcolor=refred,urlcolor=citeblue]{hyperref}
\usepackage{url}
\usepackage{amsmath,amssymb,amsthm}
\usepackage{booktabs}
\usepackage{array}
\usepackage{placeins}
\usepackage{graphicx}
\usepackage{multirow}

\theoremstyle{plain}
\newtheorem{theorem}{Theorem}
\newtheorem{lemma}{Lemma}

\theoremstyle{definition}
\newtheorem{assumption}{Assumption}
\theoremstyle{remark}
\newtheorem{remark}{Remark}

\newcommand{\thetahat}{\hat{\theta}}
\newcommand{\hull}{\mathrm{conv}}
\providecommand{\hsna}{\textit{n/a}}

\definecolor{sdgray}{gray}{0.42}
\newcommand{\sdsize}{\scriptsize}
\newcommand{\sd}[1]{{\sdsize\color{sdgray}\,\ensuremath{\pm}#1}}
\newcommand{\tabstyle}{\small\renewcommand{\sdsize}{\scriptsize}\setlength{\tabcolsep}{5pt}\setlength{\defaultaddspace}{3pt}}
\newcommand{\tabstylesmall}{\footnotesize\renewcommand{\sdsize}{\fontsize{6.5}{7.5}\selectfont}\setlength{\tabcolsep}{4.5pt}\setlength{\defaultaddspace}{3pt}}
\newcolumntype{L}[1]{>{\raggedright\arraybackslash}p{#1}}%
\newcommand{\hdtwo}[2]{\begin{tabular}[b]{@{}c@{}}#1\\#2\end{tabular}}
\newcommand{\hdtwol}[2]{\begin{tabular}[b]{@{}l@{}}#1\\#2\end{tabular}}
\newcommand{\tabnote}[1]{\par\vspace{2pt}{\footnotesize #1\par}}

\makeatletter
\newcommand{\hsaliaslabel}[2]{%
  \expandafter\global\expandafter\let\csname r@#1\expandafter\endcsname\csname r@#2\endcsname}
\makeatother

\newcommand{\repourl}{\url{https://github.com/deephoony/hullsnap}}

\newcommand{\ncutSat}{0.3}
\newcommand{\ncutExt}{0.7}
\newcommand{\ngateProbe}{0.70}
\newcommand{\ngateInv}{0.70}
\newcommand{\neligibility}{0.80}
\newcommand{\nadEdge}{1.49}
\newcommand{\nhcTrueFarBelow}{0.30}
\newcommand{\nhcTrueFarAbove}{3.80}
\newcommand{\nhcPdtFarBelow}{1.09}
\newcommand{\nhcPdtFarAbove}{3.15}
\newcommand{\nhcPdtGain}{0.06}
\newcommand{\nhcPdtSlopeAbove}{0.30}
\newcommand{\nhcPdtSlopeBelow}{0.11}
\newcommand{\npdtGainMax}{0.27}
\newcommand{\nagPdtQnear}{0.32}
\newcommand{\nagPdtQleft}{0.22}
\newcommand{\nhcDptGain}{0.46}
\newcommand{\nadDptNearAbove}{1.61}
\newcommand{\nnoPromptLo}{0.29}
\newcommand{\nnoPromptHi}{0.67}
\newcommand{\nrtgAgree}{0.03}
\newcommand{\nprBelow}{1.01}
\newcommand{\nprInside}{1.01}
\newcommand{\nprAbove}{1.04}
\newcommand{\nhcPdtAchFarAbove}{2.99}
\newcommand{\nhcPdtRetFar}{$-$185}
\newcommand{\nhcPdtRetId}{$-$28}
\newcommand{\nhcExpRetId}{$-$22}
\newcommand{\nhcExpRetFar}{$-$32}
\newcommand{\nhcDptInvFarAbove}{3.37}
\newcommand{\nsocIdPdt}{0.93}
\newcommand{\nsocOodPdt}{0.22}
\newcommand{\ngapLo}{1.4}
\newcommand{\ngapHi}{15.5}
\newcommand{\nbehGainHi}{$-$0.07}
\newcommand{\nbehGainLo}{$-$0.12}
\newcommand{\nretFarHi}{$-$179}
\newcommand{\nretFarLo}{$-$186}
\newcommand{\npdtSGain}{0.06}
\newcommand{\npdtMGain}{0.23}
\newcommand{\npdtLGain}{0.37}
\newcommand{\ndptSGain}{0.46}
\newcommand{\ndptMGain}{0.62}
\newcommand{\ndptSBeh}{0.63}
\newcommand{\ndptMBeh}{0.28}
\newcommand{\ndptSRet}{$-$104}
\newcommand{\ndptMRet}{$-$138}
\newcommand{\nnTenR}{$-$0.01}

\newcommand{\nnTenDptLo}{0.26}
\newcommand{\nnTenDptHi}{0.40}
\newcommand{\nclsSlopeLo}{0.80}
\newcommand{\nclsSlopeHi}{1.00}
\newcommand{\nclsGainHi}{$-$0.05}
\newcommand{\nclsGainLo}{$-$0.36}
\newcommand{\nclsMFHi}{$-$0.46}
\newcommand{\nclsMFLo}{$-$0.87}
\newcommand{\nscProbeBelow}{0.58}
\newcommand{\nscSpeedBelow}{1.30}
\newcommand{\nscProbeAbove}{0.93}
\newcommand{\nscSpeedAbove}{$-$3.93}
\newcommand{\nscRetFar}{$-$345}
\newcommand{\nctlRetFar}{$-$185}
\newcommand{\nsocCtlId}{0.93}
\newcommand{\nsocScId}{0.73}
\newcommand{\noracleClosed}{61}
\newcommand{\noracleSpeed}{0.80}
\newcommand{\nboundarySpeed}{2.99}
\newcommand{\nexpRetFarAbove}{$-$62}
\newcommand{\nwideCtl}{2.98}
\newcommand{\nwideTr}{3.33}
\newcommand{\nwideRatioLo}{0.14}
\newcommand{\nwideRatioHi}{0.25}
\newcommand{\npcHcGain}{1.01}
\newcommand{\npcHcFirst}{0.99}
\newcommand{\npcAdNearBelow}{$-$0.09}
\newcommand{\npcAdNearAbove}{0.19}
\newcommand{\npcAdPdtNearBelow}{$-$0.26}
\newcommand{\npcAdPdtNearAbove}{$-$0.75}
\newcommand{\npcAdGain}{0.57}
\newcommand{\npcAdPdtGain}{0.15}
\newcommand{\npcHcFarBelow}{0.30}
\newcommand{\npcHcFarAbove}{3.83}

\newcommand{\napParamCtl}{\ensuremath{657{,}822}}%
\newcommand{\napExtraStatsC}{\ensuremath{6{,}930}}%
\newcommand{\napExtraFilmB}{\ensuremath{25{,}288}}%
\newcommand{\napLzeroFull}{\ensuremath{0.90}}%
\newcommand{\napLzeroTzero}{\ensuremath{-0.10}}%
\newcommand{\napRefNearAbove}{\ensuremath{3.02}}%
\newcommand{\napRefFarAbove}{\ensuremath{3.12}}%
\newcommand{\napRefGain}{\ensuremath{-0.15}}%
\newcommand{\napRefDptGain}{\ensuremath{0.53}}%
\newcommand{\napDptGain}{\ensuremath{0.30}}%
\newcommand{\napRefAntBelow}{\ensuremath{-1.41}}%
\newcommand{\napRefAntAbove}{\ensuremath{1.07}}%
\newcommand{\napSectorEdge}{\ensuremath{1.49}}%
\newcommand{\napAntTrue}{\ensuremath{1.96}}%
\newcommand{\napSpeedCorr}{\ensuremath{0.99}}%
\newcommand{\napAntDirErr}{\ensuremath{2.6}}%
\newcommand{\napHumErr}{\ensuremath{121.5}}%
\newcommand{\napMWCorrMin}{\ensuremath{0.607}}%
\newcommand{\napMWCorrMax}{\ensuremath{0.898}}%
\newcommand{\napRtgSlope}{\ensuremath{0.03}}%
\newcommand{\napRtgGain}{\ensuremath{0.11}}%
\newcommand{\napRtgTF}{\ensuremath{0.02}}%
\newcommand{\napLzeroSlope}{\ensuremath{0.909}}%
\newcommand{\napProbeSlope}{\ensuremath{0.981}}%
\newcommand{\napInvSlope}{\ensuremath{1.008}}%
\newcommand{\napGainL}{\ensuremath{0.37}}%
\newcommand{\napGainLsd}{\ensuremath{0.12}}%
\newcommand{\napAntMBelow}{\ensuremath{-1.28}}%
\newcommand{\napAntMAbove}{\ensuremath{1.17}}%
\newcommand{\napAntDptMBelow}{\ensuremath{-1.73}}%
\newcommand{\napAntDptMAbove}{\ensuremath{1.72}}%
\newcommand{\napAntDptMGainBelow}{\ensuremath{-0.36}}%
\newcommand{\napAntDptMGainAbove}{\ensuremath{-0.11}}%
\newcommand{\napPushMSucc}{\ensuremath{0.65}}%
\newcommand{\napPushSSucc}{\ensuremath{0.57}}%
\newcommand{\napAntCtlMean}{\ensuremath{1.20}}%
\newcommand{\napAntStatsMean}{\ensuremath{1.73}}%
\newcommand{\napInvCtl}{\ensuremath{0.91}}%
\newcommand{\napInvStatsC}{\ensuremath{0.56}}%
\newcommand{\napRetStatsCFar}{\ensuremath{-345}}%
\newcommand{\napRetCtlFar}{\ensuremath{-185}}%
\newcommand{\napOracleClosed}{\ensuremath{61}}%
\newcommand{\napOracleFarV}{\ensuremath{0.80}}%
\newcommand{\napBoundFarV}{\ensuremath{2.99}}%
\newcommand{\napExpertFar}{\ensuremath{-62}}%
\newcommand{\napWideNearSpeed}{\ensuremath{3.28}}%
\newcommand{\napMetaFinal}{$0.35$ to $0.55$}%
\newcommand{\napMetaBest}{$0.62$ to $0.73$}%
\newcommand{\napMetaSpeedAbove}{\ensuremath{0.20}}%
\newcommand{\napMetaSpeedIn}{\ensuremath{1.07}}%
\newcommand{\napSpeedCap}{\ensuremath{3.08}}%
\newcommand{\napCLow}{\ensuremath{125}}%
\newcommand{\napCHigh}{\ensuremath{144}}%
\newcommand{\napDeltaMax}{\ensuremath{0.16}}%
\newcommand{\napRhoMax}{\ensuremath{0.20}}%
\newcommand{\napFloorRatioLow}{\ensuremath{0.47}}%
\newcommand{\napFloorRatioHigh}{\ensuremath{0.71}}%
\newcommand{\napCImpLow}{\ensuremath{197}}%
\newcommand{\napCImpHigh}{\ensuremath{262}}%

\title{What In-Context Reinforcement Learners\\ Infer About Unseen Tasks}

\author{Chang-Hoon Jeong, Kisung Shin\thanks{Equal contribution.}\,, Hanwool Sul\footnotemark[1]\,, Luna Sung-eun Jang\footnotemark[1]\,, Byoung-Tak Zhang\thanks{Corresponding author.} \\
Seoul National University \\
\texttt{\{kevinjeong, virtualkss, kangsul, jse9512, btzhang\}@snu.ac.kr}}

\iclrfinalcopy

\begin{document}

\maketitle

\begin{abstract}
In-context reinforcement learning agents adapt to a new task from a prompt, and success on held-out tasks is often read as generalization. We study task families that differ in one continuous parameter, such as a target speed or a body mass, and ask what an agent infers when this parameter lies beyond the range of its training tasks. Because a wrong inference and a failed execution both lower return, we read the agent's task estimate while the state is held fixed and only the prompt changes. Where this reading is reliable, the estimate of a prompted decision transformer stops at the edge of the training range, although the prompt contains the target. Larger models move the estimate slightly past the edge, but their behavior still stops there. A transformer conditioned on expert transitions moves its estimate partway beyond the edge, and classical context encoders stay inside the range. We prove that a readout which averages training tasks cannot leave their range, whereas an affine function of a prompt statistic can, and a variant built on such a function moves its estimate beyond the range. Given the correct task code, this variant restores behavior below the range but not above it, so inference and execution fail separately. Claims of generalization therefore need each test task's position relative to the training range and a reading of the estimate.
\end{abstract}

\section{Introduction}
\label{sec:intro}

An in-context reinforcement learning agent receives a few trajectories from a new task, its prompt, and must act well on that task without changing its weights.
Sequence models trained on many related tasks can do this, and the papers that introduce them report success on held-out tasks \citep{xu2022promptdt,lee2023dpt,wang2024metadt,t2mir2025,vintix2}.
Whether this success is generalization depends on where the held-out tasks lie.
In the common protocol they lie inside the range that the training tasks cover, so that combining what the agent learned on nearby training tasks solves them, which \citet{kirk2023generalisation} call interpolation.
A task beyond every training task cannot be solved this way, and the common protocol does not test it.

We study this question in its simplest setting, in which each task family varies one continuous parameter, such as a target speed, a heading, a goal position or a body mass.
We ask what an agent infers when a new task's parameter lies beyond the range of its training tasks, a question that return cannot answer.
Suppose that one agent infers a speed at the edge of its training range and runs at that speed, while another infers the right speed but cannot run that fast.
Both earn the same low return, so separating the two failures requires reading the agent's task estimate, the task on which it acts.
A transformer keeps this estimate implicit in its hidden states, where we read it with a linear probe fit on training tasks.
While the agent acts, however, its hidden states also carry the visited states and the return-to-go token, and both depend on the task.
Our main readout therefore holds the state and the return-to-go fixed and changes only the prompt.

\begin{figure}[t]
\centering
\includegraphics[width=\linewidth]{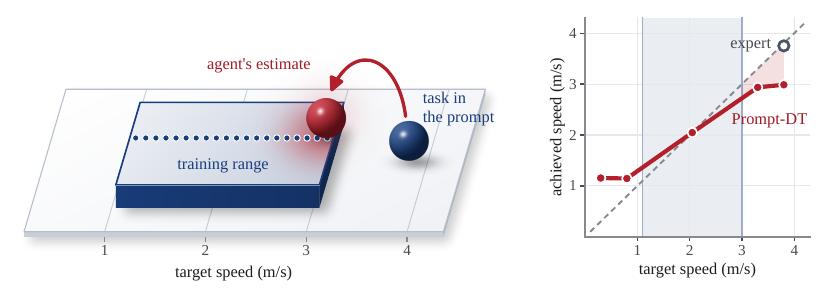}
\caption{\textbf{Asked for an unseen speed, the agent runs at the edge of its training range} (Prompt-DT on HalfCheetah-Vel). In the left panel the training tasks (dots) span the raised training range, and the estimate (red) for a task in the prompt that lies beyond the range (navy) stops at its edge. The right panel plots the achieved speed against the target speed for the agent (red) and the expert (hollow), as six-seed band means under each task's own return-to-go target.}
\label{fig:concept}
\end{figure}

Read this way, the estimate follows the task inside the convex hull of the training parameters, the smallest convex region that contains them, wherever the probe is accurate on training tasks.
Beyond the hull it stops near the edge, which we call saturation (Figure~\ref{fig:concept}), although a simple statistic of the prompt, such as its mean speed, recovers the target on both sides.
Saturation is sharpest in Prompt-DT, a decision transformer prompted with a short expert trajectory.
The second agent, mini-DPT, takes an unordered set of expert transitions and moves its estimate partway beyond the edge, while three classical context encoders keep their task vectors inside the hull.
Larger Prompt-DT models move the estimate farther outward, but their behavior stays at the edge, as does the behavior of models trained on fewer or more tasks.

Why does the estimate stop at the edge when the prompt contains the target?
One explanation consistent with these results is averaging.
Attention forms a weighted average of value vectors \citep{tsai2019kernel}, and if these vectors encode training tasks, their average cannot leave the hull \citep{yan2026}.
Under this assumption of a convex readout, staying inside the hull costs return in proportion to the distance from the hull (Theorem~\ref{thm:confinement-main}).
We do not show that the trained agents compute such an average.
We show instead that the prompt itself imposes no such limit, because an affine readout of a prompt statistic has an error that does not grow with the distance from the hull, apart from a calibration term (Theorem~\ref{thm:affine-main}).
A variant of Prompt-DT built on such a readout moves its estimate beyond the hull (Section~\ref{sec:manipulation}), which shows that a prompt statistic can carry the target there.

A correct estimate, however, is not enough.
Giving the frozen policy of this variant the code of the true target recovers much of the lost return below the hull but makes behavior worse above it (Section~\ref{sec:walls}).
Inference and execution therefore fail separately, and return alone cannot show which of the two failed.

Our contributions concern task families that vary one continuous parameter.
First, we read the task estimate with the state held fixed and find that it stops at the hull edge or partway beyond it, across agents, encoders, model sizes and training-task counts (Sections~\ref{sec:instruments} and \ref{sec:measurement}).
Second, we show that a prompt statistic can carry the estimate beyond the hull, while a correct estimate still does not restore behavior above it (Sections~\ref{sec:manipulation} and \ref{sec:walls}).
Third, we bound the return that a convex readout loses beyond the hull and show that an affine readout of a prompt statistic avoids this limit (Section~\ref{sec:theory}).
An evaluation should therefore report where each test task lies relative to the training hull and read the estimate, not return alone (Section~\ref{sec:discussion}).

\section{Related Work}
\label{sec:related}

\textbf{In-context agents and explicit context encoders.}
In-context agents condition on the task through a trajectory prompt \citep{xu2022promptdt}, a world-model task representation \citep{wang2024metadt}, mixture-of-experts layers \citep{t2mir2025}, a cross-episode learning history \citep{laskin2022ad}, or an in-context dataset from which they predict expert actions \citep{lee2023dpt,vintix2}.
Classical context encoders instead condition the policy on an explicit task vector \citep{rakelly2019pearl,zintgraf2020varibad}.
Offline variants train the encoder with a metric loss \citep{li2021focal}, behavior-invariant contrastive learning \citep{yuan2022corro}, context-shift correction \citep{gao2023csro}, entropy regularization \citep{ertrl} or world-model objectives \citep{clwm2026,metastar2026}, and the first three optimize bounds on the same mutual information \citep{li2024unicorn}.
Held-out tasks are commonly drawn from the training range, as when \citet{xu2022promptdt} place test velocities between training ones, and evaluations beyond the range or under other shifts report return or action entropy \citep{wang2024metadt,t2mir2025,vintix2}.
We are not aware of prior work that plots an in-context or explicit task estimate against the true parameter beyond the training range.

\textbf{In-context learning outside the pretraining distribution.}
Transformers trained on function classes select among the functions seen in pretraining and degrade on new ones \citep{yadlowsky2023pretraining,wang2024ood}, although more general solutions can emerge once training is diverse enough \citep{raventos2023diversity,goddard2025}.
In sequential decision making, \citet{raparthy2024generalization} ask which training distributions produce in-context learning, and a task labeled out-of-distribution need not lie beyond the hull, as most such tasks in \citet{tavt2025} lie between training regions.
Two studies ask whether in-context reinforcement learning emerges and transfers to new tasks when training is diverse enough, using random projections of offline experience \citep{kirsch2023glas} or many procedurally generated tabular MDPs \citep{wang2025anymdp}.
Both measure performance on new tasks after broad training, whereas we fix one parametric family, place the evaluation tasks beyond its hull and read the task estimate.

\textbf{Transfer bounds and convex aggregation.}
Our theory starts from the capacity limit that \citet{yan2026} show for convex aggregation, softmax attention included, and applies it to the hull of training-task parameters rather than to the hull of state-action pairs \citep{hull2025smooth}.
Attention is a kernel smoother over value vectors \citep{tsai2019kernel}, and treating it as a smoother over task parameters is an idealization, which the geometry of task vectors supports in part \citep{yan2026taskgeometry} and which other treatments of softmax attention avoid \citep{xie2026softmax}.
The lower bound of Theorem~\ref{thm:confinement-main} complements the transfer upper bound of \citet{barreto2017successor}, which grows with the distance to a solved task under shared dynamics and linear rewards.

\section{Evaluation Protocol}
\label{sec:setting}

A task family is a set of MDPs that share their state and action spaces and differ in one continuous parameter $\theta \in \Theta \subseteq \R^{d}$.
The parameter enters either the dynamics, as in hidden-parameter MDPs \citep{doshivelez2016hidden}, or the reward.
The hull $H=\hull\{\theta_1,\dots,\theta_N\}$ is the convex hull of the parameters of the $N$ training tasks, which for a scalar parameter is simply the training range.
Each evaluation task has a hull distance $d(\theta)=\min_{u\in H}\lVert\theta-u\rVert$, and we call a task with $d(\theta)=0$ in-distribution (ID) and a task with $d(\theta)>0$ out-of-distribution (OOD), which adds one quantity per task to the usual train and test split \citep{kirk2023generalisation,beck2025metarl}.

\textbf{Families and bands.}
We use fourteen families, eight in MuJoCo locomotion \citep{todorov2012mujoco} and six in MetaWorld manipulation \citep{yu2020metaworld}, each with forty tasks of which twenty are training tasks.
Ten families vary a reward parameter, namely the target speed of HalfCheetah-Vel, the heading of Ant-Dir and Humanoid-Dir, and the goal of Ant-Goal and of each MetaWorld task.
Four vary the mass or the friction of Hopper and Walker.
Held-out tasks lie in a near band just past the hull and in a far band farther out, on both sides of the range for a scalar parameter.
On the two heading families we read only the near band, because on a circle the far band approaches the opposite edge of the training arc.
Ant-Goal has a near band beyond its training half-circle and a second one past one end of it, the left-arc band.
MetaWorld has a single held-out band just beyond the box from which the training goals were sampled (Appendix~\ref{app:families}).
We leave Humanoid-Dir out of every conclusion about the agents, because even its expert's heading cannot be read reliably from the observations (Appendix~\ref{app:instruments}).

\textbf{Data and agents.}
Every task has an offline dataset from its own soft actor-critic (SAC) run \citep{haarnoja2018sac,fu2020d4rl}, and the final policy of that run, the SAC expert, solves every held-out task.
We study two transformers that represent the two common ways of taking the context, as an ordered trajectory or as an unordered set of transitions.
Prompt-DT \citep{xu2022promptdt} is a decision transformer \citep{chen2021dt} that attends to a short expert trajectory from the task, its prompt.
Our second agent, mini-DPT, is a small version of the Decision-Pretrained Transformer \citep{lee2023dpt} that takes an unordered set of expert transitions from the task and predicts the expert's action at a query state.
We also read three classical context encoders in Section~\ref{sec:measurement}, and Appendix~\ref{app:selfcontext} reports agents that build their context from their own episodes.
Each agent has six seeds.
We read an agent only if its return on training tasks, scaled so that a random policy scores zero and the expert one, reaches \neligibility, and Meta-DT \citep{wang2024metadt} fails this test (Appendix~\ref{app:supporting}).
Prompt-DT also receives a return-to-go token, the reward left to collect, whose initial value we set either to each task's expert return or to one constant per family, the mean expert return of its training tasks.
Each caption names the target it uses, and on HalfCheetah-Vel the two targets give nearly the same readouts (Section~\ref{sec:measurement}).

\section{Readouts}
\label{sec:instruments}

The agents never output the task parameter, so we read their estimate in four ways, namely with two probes, with action inversion and from behavior.

\textbf{Probes.}
A probe is a ridge regression \citep{gurnee2024spacetime} from the agent's hidden states to the task parameter, fit on training tasks only, with the layer and the penalty chosen by cross-validation over tasks.
Related work probes world states \citep{li2023emergent} and extracts task vectors \citep{hendel2023taskvectors}, but a probe's accuracy can reflect the probe as much as the representation \citep{hewitt2019control}.
Each probe therefore has an input control, the same probe fit on the input tokens before any attention.
The rollout-state probe uses the agent's own rollouts, whose visited states and return-to-go tokens both depend on the task, so it cannot attribute the estimate to the prompt.
The fixed-state probe holds everything except the prompt fixed, in one of two forms.
The first-step probe uses the first time step, at which neither the observation nor the return-to-go depends on the task.
The teacher-forced probe replays one reference trajectory under every task's prompt, with the return-to-go fixed to its value on the reference task.
For Prompt-DT the input control of a fixed-state probe then recovers nothing, so whatever the probe recovers comes from the prompt.

\textbf{The canonical window.}
We chose the canonical window, the first five steps of the teacher-forced replay, after seeing the first results, because the estimate moves farthest in it and the test is thus hardest for our claim.
Appendix~\ref{app:instruments} reports the other windows.

\textbf{Action inversion and behavior.}
Action inversion takes as the estimate the task of the training-task expert whose action best matches the agent's action.
It fails where the experts act alike or the policy barely moves, and it is invalid at the first step, so the probe remains our fixed-state readout.
Behavior needs no model of the agent, since we read the speed or heading that the agent reaches.
In MetaWorld we read the success rate and the expert-relative gap, the signed distance along the shifted goal axis between the final positions of the agent and the expert.
We compare with the expert there because even the expert's readout tracks the goal only loosely (Appendix~\ref{app:instruments}).

\textbf{How far a readout moves.}
For each readout we report its slope against the parameter inside the hull and a pooled gain beyond it.
The pooled gain sums the readout minus the nearest hull edge over the out-of-hull tasks of a family and divides this sum by the same sum for the true parameter.
A gain of zero means that the readout stops at the edge, and a gain of one means that it recovers the target.
We fixed the cutoffs in advance and call a gain of at most \ncutSat{} saturation, a gain of at least \ncutExt{} extrapolation and any gain between them partial recovery.
On Ant-Goal we report $q$, the fraction of the displacement from the nearest training goal to the true goal that the estimate recovers.
A readout is read only if it passes a gate fixed before evaluation, a cross-validated $R^2$ of at least \ngateProbe{} for a probe or a top-one accuracy of at least \ngateInv{} for inversion.
Readouts that fall just short of their gate are never read as results (Appendix~\ref{app:instruments}).

As a positive control we also apply the fixed-state probe to statsC (Section~\ref{sec:manipulation}), a variant whose estimate left the hull while it acted.
Before this run we predicted a pooled gain of at least \ncutExt{} in the canonical window (Appendix~\ref{app:poscontrol}).

\section{Results}
\label{sec:measurement}

\begin{figure}[t]
\centering
\includegraphics[width=\linewidth]{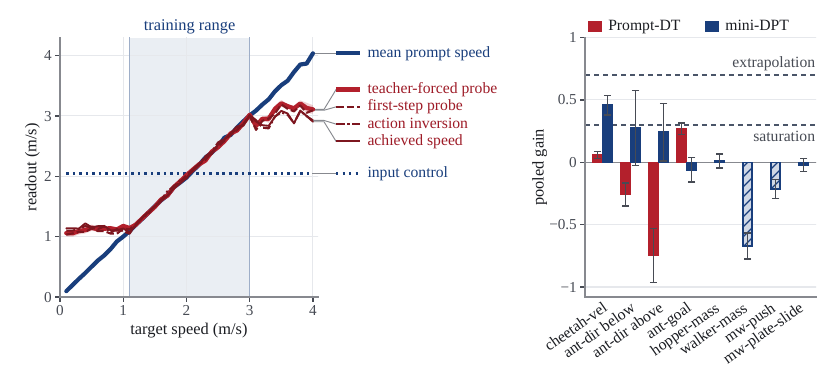}
\caption{\textbf{The prompt contains the target, but the estimate stops at the edge.} The left panel shows readouts of Prompt-DT on HalfCheetah-Vel against the target speed under the constant return-to-go target, as six-seed means with the standard-deviation band of the teacher-forced probe. The right panel shows the pooled gain of the teacher-forced probe wherever it passes its gate, as six-seed means with standard-deviation bars. The dashed lines mark the two cutoffs, hatched bars mark cells that pass in the canonical window alone, and the two Ant-Dir groups are the near bands below and above the training range.}
\label{fig:saturation}
\end{figure}

\begin{table}[t]
\caption{\textbf{With the state held fixed, the estimate stops at the hull edge.} Teacher-forced probe, canonical window, constant return-to-go target, for every family and agent whose probe passes its gate. The gain is pooled over the held-out bands, except that Ant-Dir has one gain per side of the training sector, Ant-Goal has $q$, and the MetaWorld gain starts from the edge of the training goal box. Six seeds, mean $\pm$ standard deviation, and $\dagger$ marks a probe that passes in this window alone.}
\label{tab:fixedstate}
\par\vspace{3pt}{\centering\tabstyle\begin{tabular}{@{}lllccc@{}}
\toprule
Family & Agent & Held-out tasks & Probe $R^2$ & Slope inside & Gain beyond \\
\midrule
HalfCheetah-Vel & Prompt-DT & all bands & 0.96 & 0.99\sd{0.02} & \phantom{$-$}0.06\sd{0.03} \\
 & mini-DPT & all bands & 0.96 & 0.98\sd{0.00} & \phantom{$-$}0.46\sd{0.08} \\
\addlinespace
Ant-Dir & Prompt-DT & near band, below & 0.90 & 0.99\sd{0.00} & $-$0.26\sd{0.09} \\
 &  & near band, above &  &  & $-$0.75\sd{0.22} \\
 & mini-DPT & near band, below & 0.89 & 0.99\sd{0.01} & \phantom{$-$}0.28\sd{0.30} \\
 &  & near band, above &  &  & \phantom{$-$}0.24\sd{0.23} \\
\addlinespace
Ant-Goal & Prompt-DT & near band & 0.98 & 0.99\sd{0.01} & \phantom{$-$}0.32\sd{0.03} \\
 &  & left-arc band &  &  & \phantom{$-$}0.22\sd{0.08} \\
 & mini-DPT & near band & 0.84 & 0.96\sd{0.02} & $-$0.07\sd{0.11} \\
 &  & left-arc band &  &  & $-$0.07\sd{0.11} \\
\addlinespace
Hopper-Mass & mini-DPT & all bands & 0.81 & 0.94\sd{0.04} & \phantom{$-$}0.01\sd{0.06} \\
Walker-Mass & mini-DPT$^{\dagger}$ & all bands & 0.71 & 0.95\sd{0.03} & $-$0.67\sd{0.10} \\
MetaWorld push & mini-DPT$^{\dagger}$ & held-out band & 0.72 & 0.96\sd{0.03} & $-$0.21\sd{0.08} \\
MetaWorld plate-slide & mini-DPT & held-out band & 0.78 & 0.93\sd{0.03} & $-$0.02\sd{0.05} \\
\bottomrule
\end{tabular}\par}
\end{table}
\paragraph{Does the estimate leave the hull when the state is fixed?}
With the state held fixed, Prompt-DT's estimate saturates on all three families on which its probe passes the gate (Table~\ref{tab:fixedstate}).
Over both agents the probe passes on seven of the fourteen families, two of them in the canonical window alone.
For Prompt-DT it passes only on HalfCheetah-Vel, Ant-Dir and Ant-Goal, so on the mass and friction families and on every MetaWorld family our evidence about Prompt-DT is behavioral.
On HalfCheetah-Vel the far bands centered at \nhcTrueFarBelow{} and \nhcTrueFarAbove{} m/s are read at \nhcPdtFarBelow{} and \nhcPdtFarAbove{} m/s, near the hull edges (Appendix~\ref{app:bandmeans}), and the pooled gain is \nhcPdtGain.
Above the hull the estimate is not completely flat, however, since it keeps a small positive slope of \nhcPdtSlopeAbove{} against the target, compared with \nhcPdtSlopeBelow{} below the hull.
Over all gate-passing cells of Prompt-DT in any window, the pooled gain is at most \npdtGainMax, except \npdtLGain{} for the largest model in the canonical window (Figure~\ref{fig:saturation}, right).
On Ant-Dir the estimate stays inside the training arc, and on Ant-Goal it recovers a fraction of \nagPdtQnear{} of the displacement on the radial near band and \nagPdtQleft{} on the left-arc band.
The estimate of mini-DPT moves partway beyond the hull, with a pooled gain of \nhcDptGain{} on HalfCheetah-Vel and a near-band mean of \nadDptNearAbove{} rad on Ant-Dir against an arc edge of \nadEdge{} rad.
It recovers nothing on Ant-Goal, and on the four families on which only mini-DPT can be read, the two mass families and MetaWorld push and plate-slide, it stays at or inside the edge.

\paragraph{Does the probe read the prompt, and does the prompt contain the target?}
Two controls show that the fixed-state probe reads the prompt.
With the state and the return-to-go fixed, removing the prompt leaves the probe nothing to recover, and replaying an out-of-hull reference trajectory gives the same stop at the edge (Appendix~\ref{app:rtgcontrols}).
While the agent acts without a prompt, by contrast, the probe still reaches a cross-validated $R^2$ between \nnoPromptLo{} and \nnoPromptHi, because the return-to-go token falls by each step's reward, which is why the canonical window is teacher-forced.
On HalfCheetah-Vel the two return-to-go targets give acting readouts whose slopes and band means agree within \nrtgAgree{} (Appendix~\ref{app:rtgcontrols}).
The prompt itself contains the target, since regressing the mean speed in Prompt-DT's prompt on the target gives slopes of \nprBelow, \nprInside{} and \nprAbove{} below, inside and above the hull (Appendix~\ref{app:supporting}).
The estimate thus stops because of how the model uses the prompt, not because of what the prompt contains.
Nor does the probe stop at the edge by construction.
On statsC, the same probe under the same fixed states passes its gate and gives a pooled gain of \npcHcGain{} on HalfCheetah-Vel, above the \ncutExt{} that we had predicted (Appendix~\ref{app:poscontrol}).

\begin{table}[t]
\caption{\textbf{Behavior stops where the estimate stops.} Each task's own return-to-go target, six seeds, mean $\pm$ standard deviation. The upper part gives the slope inside the hull and the gain beyond it as in Table~\ref{tab:fixedstate}. The lower part gives MetaWorld success and the expert-relative gap, and $\ddagger$ marks a rate from the rollouts under the constant target, because the main rollouts of that cell did not log success.}
\label{tab:snapgrid}
\label{tab:metaworld}
\par\vspace{3pt}{\centering\tabstyle\begin{tabular}{@{}lllcccc@{}}
\toprule
 &  &  & \multicolumn{2}{c}{action inversion} & \multicolumn{2}{c}{achieved speed or heading} \\
\cmidrule(lr){4-5}\cmidrule(lr){6-7}
Family & Agent & Held-out tasks & slope & gain & slope & gain \\
\midrule
HalfCheetah-Vel & Prompt-DT & all bands & 1.01\sd{0.00} & $-$0.07\sd{0.04} & 1.01\sd{0.01} & $-$0.08\sd{0.05} \\
 & mini-DPT & all bands & 1.02\sd{0.01} & \phantom{$-$}0.52\sd{0.04} & 1.05\sd{0.02} & \phantom{$-$}0.63\sd{0.15} \\
\addlinespace
Ant-Dir & Prompt-DT & near band, below & 0.98\sd{0.01} & \phantom{$-$}0.01\sd{0.07} & 1.00\sd{0.02} & $-$0.24\sd{0.18} \\
 &  & near band, above &  & $-$0.63\sd{0.08} &  & $-$0.65\sd{0.12} \\
 & mini-DPT & near band, below & 0.99\sd{0.01} & \phantom{$-$}0.17\sd{0.05} & 1.00\sd{0.01} & $-$0.27\sd{0.26} \\
 &  & near band, above &  & $-$0.03\sd{0.09} &  & \phantom{$-$}0.23\sd{0.17} \\
\addlinespace
Ant-Goal & Prompt-DT & near band & 0.82\sd{0.05} & $-$0.46\sd{0.07} & \hsna & \hsna \\
 &  & left-arc band &  & $-$0.29\sd{0.07} &  &  \\
 & mini-DPT & near band & 0.96\sd{0.02} & $-$0.27\sd{0.06} & \hsna & \hsna \\
 &  & left-arc band &  & $-$0.13\sd{0.04} &  &  \\
\bottomrule
\end{tabular}\par}
\vspace{3pt}
\par\vspace{3pt}{\centering\tabstyle\begin{tabular}{@{}lcccc@{}}
\toprule
 & \multicolumn{2}{c}{success on the held-out band} & \multicolumn{2}{c}{gap to the expert (cm)} \\
\cmidrule(lr){2-3}\cmidrule(lr){4-5}
MetaWorld family & Prompt-DT & mini-DPT & Prompt-DT & mini-DPT \\
\midrule
reach & 0.60\sd{0.08} & \hsna & \phantom{0}$-$4.7\sd{0.1} & $-$5.0\sd{0.9} \\
reach-wall & 0.65\sd{0.05}\rlap{$^{\ddagger}$} & \hsna & \phantom{0}$-$4.7\sd{0.5} & $-$7.0\sd{0.5} \\
push & 0.55\sd{0.10} & 0.63\sd{0.13} & \phantom{0}$-$4.1\sd{0.8} & $-$1.4\sd{0.7} \\
soccer & 0.22\sd{0.12} & 0.32\sd{0.11} & $-$15.5\sd{7.6} & $-$8.8\sd{2.8} \\
pick-place & 0.63\sd{0.17} & 0.73\sd{0.08} & \phantom{0}$-$2.9\sd{2.7} & $-$4.0\sd{0.7} \\
plate-slide & 0.72\sd{0.07} & 0.87\sd{0.05} & \phantom{0}$-$4.8\sd{0.6} & $-$3.6\sd{0.4} \\
\bottomrule
\end{tabular}\par}
\end{table}
\paragraph{Does behavior leave the hull?}
Behavior stops where the estimate stops (Table~\ref{tab:snapgrid}).
On HalfCheetah-Vel Prompt-DT's achieved speed follows the target inside the hull but reaches only \nhcPdtAchFarAbove{} m/s on the far band centered at \nhcTrueFarAbove{} m/s (Appendix~\ref{app:bandmeans}).
Its return there is \nhcPdtRetFar{} against \nhcPdtRetId{} on training tasks, whereas the expert's return falls only from \nhcExpRetId{} to \nhcExpRetFar.
Action inversion agrees with behavior wherever it passes its gate, which it does on HalfCheetah-Vel for both agents and on Ant-Goal for mini-DPT.
The far-band inversion of mini-DPT reaches \nhcDptInvFarAbove{} m/s, beyond the edge and short of the target.
On MetaWorld, where no probe of Prompt-DT passes, behavior shows the same shortfall, with every expert-relative gap on the held-out band between \ngapLo{} and \ngapHi{} cm short of the expert.
Success falls on the held-out band for every family and agent with a logged success flag, on soccer for example from \nsocIdPdt{} to \nsocOodPdt{} for Prompt-DT, while the expert always succeeds (Appendix~\ref{app:fullresults}).

\begin{table}[t]
\caption{\textbf{Size moves the estimate slightly and the behavior not at all} (HalfCheetah-Vel, constant return-to-go target for Prompt-DT). The fixed-state probes are the canonical window and the first step, and the behavioral readouts are the achieved speed and action inversion. Six seeds, mean $\pm$ standard deviation. The task-count variants are small (S).}
\label{tab:scale}
\par\vspace{3pt}{\centering\tabstyle\begin{tabular}{@{}llccccc@{}}
\toprule
 &  & \multicolumn{2}{c}{pooled gain, fixed state} & \multicolumn{2}{c}{pooled gain, behavior} & far-band \\
\cmidrule(lr){3-4}\cmidrule(lr){5-6}
Model & Parameters & canonical & first step & speed & inversion & return \\
\midrule
Prompt-DT (S) & 0.66\,M & \phantom{$-$}0.06\sd{0.03} & \phantom{$-$}0.05\sd{0.08} & $-$0.08\sd{0.05} & $-$0.07\sd{0.04} & $-$186\sd{6} \\
Prompt-DT-M & 4.86\,M & \phantom{$-$}0.23\sd{0.03} & \phantom{$-$}0.23\sd{0.08} & $-$0.07\sd{0.04} & $-$0.05\sd{0.03} & $-$179\sd{4} \\
Prompt-DT-L & 38.08\,M & \phantom{$-$}0.37\sd{0.12} & \phantom{$-$}0.25\sd{0.08} & $-$0.10\sd{0.03} & $-$0.07\sd{0.03} & $-$180\sd{2} \\
Prompt-DT, 39-task & S & \phantom{$-$}0.08\sd{0.05} & \phantom{$-$}0.04\sd{0.08} & $-$0.07\sd{0.04} & $-$0.06\sd{0.03} & $-$182\sd{4} \\
Prompt-DT, 10-task & S & $-$0.07\sd{0.03} & $-$0.15\sd{0.05} & $-$0.12\sd{0.02} & $-$0.08\sd{0.02} & $-$186\sd{2} \\
\addlinespace
mini-DPT (S) & 0.80\,M & \phantom{$-$}0.46\sd{0.08} & \phantom{$-$}0.25\sd{0.13} & \phantom{$-$}0.63\sd{0.15} & \phantom{$-$}0.52\sd{0.04} & $-$104\sd{6} \\
mini-DPT-M & 6.33\,M & \phantom{$-$}0.62\sd{0.07} & \phantom{$-$}0.52\sd{0.04} & \phantom{$-$}0.28\sd{0.05} & \phantom{$-$}0.19\sd{0.03} & $-$138\sd{7} \\
mini-DPT, 10-task & S & \phantom{$-$}0.45\sd{0.14} & \phantom{$-$}0.15\sd{0.18} & \phantom{$-$}0.29\sd{0.06} & \phantom{$-$}0.26\sd{0.06} & $-$139\sd{3} \\
\bottomrule
\end{tabular}\par}
\end{table}
\paragraph{Do model size and training-task count change the answer?}
Prompt-DT's behavior responds to neither (Table~\ref{tab:scale}).
Across its three model sizes and its variants with ten and thirty-nine training tasks, the pooled gain of the achieved speed stays between \nbehGainLo{} and \nbehGainHi, and the far-band return between \nretFarLo{} and \nretFarHi.
The fixed-state estimate, by contrast, moves outward with size, with canonical-window pooled gains of \npdtSGain, \npdtMGain{} and \npdtLGain{} for the small, medium and large models.
The large model thus crosses the cutoff of \ncutSat{} into partial recovery in the canonical window, while its other windows and its behavior stay below it.
A larger mini-DPT also moves its estimate farther out, with a pooled gain rising from \ndptSGain{} to \ndptMGain, but uses it less.
The pooled gain of its achieved speed falls from \ndptSBeh{} to \ndptMBeh{} and its far-band return from \ndptSRet{} to \ndptMRet.

With ten training tasks, every other training speed, Prompt-DT does not even fill the gaps between its training speeds.
On the in-hull speeds on which it never trained, its canonical-window estimate recovers a fraction of \nnTenR{} of the distance from the nearest training speed to the target.
By contrast, mini-DPT recovers between \nnTenDptLo{} and \nnTenDptHi{} of each gap (Appendix~\ref{app:sweep}).
Returning the nearest training task is the extreme case of the convex readout of Section~\ref{sec:theory}, and beyond the hull this nearest task is the edge task.

\paragraph{Do explicit context encoders behave differently?}
Their task vectors also stay inside the hull (Appendix~\ref{app:classical8}).
We read CSRO \citep{gao2023csro}, UNICORN \citep{li2024unicorn} and ER-TRL \citep{ertrl} with the same probe on eight families, and they pass the gate on nineteen of the twenty-four cells.
On these cells the slope inside the hull lies between \nclsSlopeLo{} and \nclsSlopeHi, and every out-of-hull gain is negative, from \nclsGainHi{} to \nclsGainLo{} on HalfCheetah-Vel and Ant-Goal and from \nclsMFHi{} to \nclsMFLo{} on the mass and friction families.

\section{Intervention}
\label{sec:manipulation}

Since the prompt contains the target even where the estimate stops (Section~\ref{sec:measurement}), we change only how the prompt reaches the policy and keep the family, data, backbone and training budget of Prompt-DT, the control.
The variant statsC replaces attention across episodes with a hand-designed prompt statistic that does not depend on the order of transitions \citep{zaheer2017deepsets}.
A learned affine map turns this statistic into a task code, and the code modulates the backbone through FiLM \citep{perez2018film}.
The variant filmB, trained on HalfCheetah-Vel alone, keeps the task code but learns the statistic, and both variants add few parameters to the control (Appendix~\ref{app:arms}).
The two variants show only what a prompt statistic can pass to the policy, so they are not a test of whether attention causes the saturation, and we do not propose them as a method.
We chose their statistics and families after seeing the held-out bands, and the negative control at the end of this section tests that choice.

\begin{table}[t]
\caption{\textbf{With statsC, estimate and behavior follow the target on one side.} Slope of each readout against the target beyond the hull, or on the near band for Ant-Dir, under each task's own return-to-go target with six seeds. The control is Prompt-DT, and bold marks the largest response in each row.}
\label{tab:swap}
\par\vspace{3pt}{\centering\tabstyle\begin{tabular}{@{}lcccccc@{}}
\toprule
 & \multicolumn{3}{c}{below the hull or sector} & \multicolumn{3}{c}{above the hull or sector} \\
\cmidrule(lr){2-4}\cmidrule(lr){5-7}
Readout & control & filmB & statsC & control & filmB & statsC \\
\midrule
\multicolumn{7}{l}{\emph{HalfCheetah-Vel}} \\
\quad action inversion & \phantom{$-$}0.00\sd{0.07} & 0.26\sd{0.18} & \phantom{$-$}\textbf{0.57}\sd{0.28} & \phantom{$-$}0.15\sd{0.03} & \textbf{0.41}\sd{0.18} & $-$3.61\sd{0.93} \\
\quad rollout-state probe & $-$0.01\sd{0.05} & 0.29\sd{0.15} & \phantom{$-$}\textbf{0.58}\sd{0.16} & \phantom{$-$}0.15\sd{0.04} & 0.45\sd{0.10} & \phantom{$-$}\textbf{0.93}\sd{0.17} \\
\quad input control & \phantom{$-$}0.03\sd{0.06} & 0.10\sd{0.09} & $-$0.13\sd{0.43} & \phantom{$-$}0.08\sd{0.02} & 0.24\sd{0.10} & $-$2.46\sd{0.55} \\
\quad achieved speed & $-$0.01\sd{0.07} & 0.27\sd{0.26} & \phantom{$-$}\textbf{1.30}\sd{0.15} & \phantom{$-$}0.12\sd{0.02} & \textbf{0.43}\sd{0.16} & $-$3.93\sd{0.96} \\
\addlinespace
\multicolumn{7}{l}{\emph{Ant-Dir}, near band} \\
\quad rollout-state probe & \phantom{$-$}\textbf{0.36}\sd{0.10} & \hsna & \phantom{$-$}0.31\sd{0.09} & $-$0.15\sd{0.04} & \hsna & \phantom{$-$}\textbf{0.74}\sd{0.12} \\
\quad input control & \phantom{$-$}0.37\sd{0.08} & \hsna & \phantom{$-$}0.35\sd{0.20} & \phantom{$-$}0.04\sd{0.11} & \hsna & $-$0.10\sd{0.24} \\
\quad achieved heading & \phantom{$-$}\textbf{0.33}\sd{0.21} & \hsna & \phantom{$-$}0.13\sd{0.40} & \phantom{$-$}0.04\sd{0.05} & \hsna & \phantom{$-$}\textbf{0.66}\sd{0.34} \\
\bottomrule
\end{tabular}\par}
\end{table}
\paragraph{Locomotion.}
The variants act with each task's own return-to-go target (Table~\ref{tab:swap}).
Below the hull on HalfCheetah-Vel, the rollout-state probe and the achieved speed of statsC move with the target, with slopes of \nscProbeBelow{} and \nscSpeedBelow, while those of the control stay flat.
Above the hull the probe of statsC still follows the target with a slope of \nscProbeAbove, but its achieved speed falls with a slope of \nscSpeedAbove.
Over both far bands its return drops to \nscRetFar, against \nctlRetFar{} for the control.
The estimate of statsC thus leaves the hull on both sides, while its behavior follows the estimate only below the hull.
On Ant-Dir the probe and the heading of statsC respond above the training sector, where its near-band estimate crosses the edge (Appendix~\ref{app:manipmw}).
We do not use action inversion for statsC, because its accuracy on training tasks falls below the gate.

\paragraph{Manipulation.}
On the five MetaWorld families of the intervention, which only behavior can measure, statsC raises held-out success on each (Appendix~\ref{app:manipmw}).
It also shrinks the gap to the expert on each family, on pick-place to a value indistinguishable from zero.
Success on training tasks falls on four of the five families, however, and most on soccer, from \nsocCtlId{} to \nsocScId.

\paragraph{Negative control.}
We also trained statsC on the four mass and friction families and on push, which a check of each statistic on training tasks had excluded (Appendix~\ref{app:stats}).
Before any result we predicted that it would fail the eligibility test or the probe gate, or else match the control beyond the hull.
It passes the eligibility test in all five families, but its rollout-state probe fails the gate in every family and seed, as the control's does, so the prediction holds (Appendix~\ref{app:negctrl}).
The gains of statsC thus come from the information in its statistic, not from the choice of families.

\section{Inference and Execution}
\label{sec:walls}

The intervention lets us give the policy the correct task code and ask whether behavior then leaves the hull.
On HalfCheetah-Vel the code of statsC is an affine function of the mean prompt speed, so substituting the true target gives the oracle code exactly.
The measured code, computed from the prompt, earns the same return as the oracle code in every band within seed variation (Appendix~\ref{app:supporting}), so we compare the oracle code with the boundary code, which belongs to the nearest training target.

\begin{figure}[t]
\centering
\includegraphics[width=\linewidth]{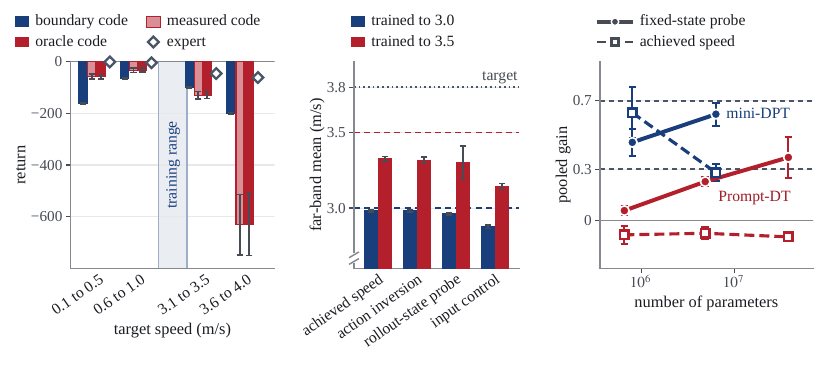}
\caption{\textbf{Inference fails below the hull and execution fails above it, while model size moves only the estimate.} The left panel shows the return per band for the boundary, measured and oracle codes under each task's own return-to-go target, with the expert as diamonds. The middle panel shows far-band readouts before and after the training range is widened, over three seeds. The old and new training edges are dashed, the far-band target is dotted, and the speed axis does not start at zero. The right panel shows the pooled gain against the number of parameters under the constant return-to-go target. Solid lines are the fixed-state probe, dashed lines are the achieved speed, and the horizontal dashed lines are the cutoffs. Error bars show standard deviations.}
\label{fig:walls}
\end{figure}

Whether the correct code helps depends on the side of the hull (Figure~\ref{fig:walls}, left).
Below the hull the oracle code closes \noracleClosed{} percent of the return gap between the boundary code and the expert.
Above the hull it does worse than the boundary code.
On the far band the policy runs at \noracleSpeed{} m/s with the oracle code and at \nboundarySpeed{} m/s with the boundary code, while the expert reaches a return of \nexpRetFarAbove.
The reward penalizes speed error equally in both directions, but the actions available to the policy are not symmetric.
Standing still is close to a slow target, whereas the gait learned from the training tasks limits the top speed.
Inference thus fails below the hull and execution fails above it, and return alone shows only their combined effect.

The size sweep of Section~\ref{sec:measurement} gives the same separation without an oracle (Figure~\ref{fig:walls}, right), since larger models move the fixed-state estimate farther out while behavior does not follow.

Widening the training range with ten exactly relabeled tasks, a controlled analog of virtual-task methods \citep{lee2021ldm,tavt2025}, moves the edge without removing it (Figure~\ref{fig:walls}, middle).
The far-band achieved speed moves from \nwideCtl{} to \nwideTr{} m/s, toward the new edge but not past it, and beyond the new edge the readouts keep only \nwideRatioLo{} to \nwideRatioHi{} of their slope inside the range (Appendix~\ref{app:supporting}).

\section{Theory}
\label{sec:theory}

Which readout stops at the edge even when the prompt contains the target?
We analyze two idealized readouts rather than the trained agents, and Appendix~\ref{app:proofs} states every assumption.
Write $\thetahat(x)$ for the estimate formed from a prompt $x$ and $\thetahat_{\mathrm{att}}(x)$ for its assumed convex component.
Write $J_\theta(\pi)$ for the return of a policy $\pi$ on task $\theta$, with best value $J^{\star}(\theta)$.
Attention averages value vectors \citep{tsai2019kernel}, and our idealization, the convex readout, assumes that it averages the training parameters themselves, so that the average cannot leave their hull \citep{yan2026}.
Theorem~\ref{thm:confinement-main} gives the resulting cost in return.

\begin{theorem}[Hull confinement and its return cost]
\label{thm:confinement-main}
Under Assumptions~\ref{ass:kernel}--\ref{ass:sharp}, suppose the convex component is $\thetahat_{\mathrm{att}}(x)=\sum_i w_i(x)\theta_i$ and the total residual has a finite uniform norm bound and outward component at most $\delta_{\mathrm{out}}(\theta)$.
Suppose also that the prompt estimate is fixed during an episode and that absolute suboptimality grows at least linearly with estimate error near $H$.
Then $\thetahat_{\mathrm{att}}(x)\in H$, the error is at least $d(\theta)-\delta_{\mathrm{out}}(\theta)$ off the hull, and
\begin{equation}
J^{\star}(\theta) - J_{\theta}\bigl(\pi_{\thetahat(x_0)}\bigr) \;\ge\; c\,\max\bigl\{0,\; d(\theta)-\delta_{\mathrm{out}}(\theta)\bigr\},
\label{eq:floor}
\end{equation}
which is at least $c(1-\rho)\,d(\theta)$, linear in hull distance, whenever the outward slack is proportional, $\delta_{\mathrm{out}}(\theta) \le \rho\,d(\theta)$ with $\rho \in [0,1)$.
\end{theorem}

The theorem holds only under its assumptions, and we do not show that the trained agents compute a convex average.
The convex readout is therefore one explanation consistent with the saturation of Section~\ref{sec:measurement}, not an established mechanism.
With constants measured on HalfCheetah-Vel through statsC as a surrogate, the bound of Equation~\eqref{eq:floor} holds in every band and stays below the measured loss of Prompt-DT (Appendix~\ref{app:thm1const}).

Theorem~\ref{thm:confinement-main} holds whether or not the prompt contains the parameter, and since it does (Section~\ref{sec:measurement}), we ask which readout can use it.
Fix a per-transition feature map $\phi$ into $\R^{m}$ and use its average $\psi(c)$ as a summary that does not depend on the order of transitions \citep{zaheer2017deepsets}.
Theorem~\ref{thm:affine-main} also assumes that the $n$ transitions are independent.
Require $\mathbb{E}[\phi(z_t)]=A\theta+b$ on and off the hull, with $A$ of full column rank.
Fit $(A,b)$ on calibration contexts from training tasks and invert it as $\mathcal{R}(c)=\widehat{A}^{+}(\psi(c)-\hat b)$.

\begin{theorem}[Affine readout, error uniform in hull distance up to a calibration term]
\label{thm:affine-main}
Under Assumptions~\ref{ass:affine}--\ref{ass:design}, write $\kappa=\lVert A^{+}\rVert$ and $R_H=\max_{u\in H}\lVert u\rVert$. Let $\varepsilon_n(\eta)$ and $\varepsilon_B(\eta')$ be the deviations in Appendix~\ref{app:proofs}, and suppose $\kappa\varepsilon_B(\eta')\le 1/2$. With probability at least $1-\eta'$ over the calibration contexts, for every $\theta\in\Theta_{\mathrm{ev}}$ an independent $c\sim D_\theta$ satisfies, with probability at least $1-\eta$,
\begin{equation}
\bigl\lVert \mathcal{R}(c)-\theta \bigr\rVert \;\le\; 2\kappa\,\varepsilon_n(\eta) \;+\; 2\kappa\,\varepsilon_B(\eta')\bigl(1+R_H+d(\theta)\bigr).
\label{eq:thm2}
\end{equation}
Independently of calibration, the population readout $\mathcal{R}^{\star}(c)=A^{+}(\psi(c)-b)$ satisfies $\lVert\mathcal{R}^{\star}(c)-\theta\rVert\le\kappa\varepsilon_n(\eta)$ with probability at least $1-\eta$.
\end{theorem}

The population readout has no term in hull distance because it is not a convex average, and the fitted readout adds only a calibration term that grows with hull distance.
The variant statsC follows this design without meeting every assumption (Remark~\ref{rem:limits}), and it shows that a readout of this kind is possible in a trained agent.
Theorem~\ref{thm:affine-main} bounds the estimate and not the return, so it does not say whether a policy can act on a code beyond the hull, and Section~\ref{sec:walls} gives a case in which it cannot.

\section{Discussion}
\label{sec:discussion}

For task families that vary one continuous parameter, our measurements give a consistent answer.
With the state held fixed, Prompt-DT infers the task up to the hull edge and little beyond, and three classical encoders also keep their task vectors inside the hull.
The probe does not impose this limit, since the estimate of statsC, read by the same probe under the same fixed states, follows the target beyond the hull on HalfCheetah-Vel.
The estimate of mini-DPT leaves the hull partway, and larger models move the estimate farther out, while the behavior of Prompt-DT still stops at the edge and that of mini-DPT gets worse.
A correct code recovers most of the lost return below the hull but slows the agent sharply above it, so inference and execution fail separately.
Training on a wider range moves the edge outward but does not remove it, since the readouts respond far less beyond the new edge.

Two practices follow from these findings.
A paper that claims generalization should state where each test task lies relative to the training region \citep{kirk2023generalisation}.
A paper that reports what an agent inferred should read the estimate with the state fixed, because return alone shows only the combined effect of inference and execution.

\paragraph{Limitations.}
Our claims have six limits, and the first is that every family varies one continuous parameter, so discrete or structural task changes, mixtures of families and transfer across environments are outside our protocol.
Second, the fixed-state probe passes its gate for Prompt-DT only on HalfCheetah-Vel, Ant-Dir and Ant-Goal, so on the mass, friction and MetaWorld families our evidence about Prompt-DT is behavioral.
Third, we chose the canonical window after the first results, as the fixed-state window in which the estimate moves farthest.
Fourth, we chose the statistics and families of the intervention after seeing the held-out bands, so its gains are a demonstration and not a forecast, although the negative control behaved as predicted.
Fifth, both theorems are conditional, and statsC does not meet every assumption of Theorem~\ref{thm:affine-main}.
Sixth, the size and task-count sweeps cover HalfCheetah-Vel alone, and Ant-Goal has no far band.

\paragraph{Open questions.}
Our results concern one family at a time, whereas \citet{wang2025anymdp} and \citet{kirsch2023glas} train across structurally different tasks, and whether such diverse training lets the inferred parameter leave the hull of one family is an open question.
It is also open which readout other than a convex average a sequence model can learn, and which policy can act on a code beyond its imitation data.

\label{sec:mainend}
\par\message{^^JPAGEFILL total=\the\pagetotal\space goal=\the\pagegoal^^J}
\clearpage
\section*{Acknowledgments}
\label{sec:ack}

This work was partly supported by grants from the IITP (RS-2021-II211343-GSAI/10\%, RS-2022-II220951-LBA/10\%, RS-2022-II220953-PICA/10\%, RS-2026-25553157-MIACC/10\%), the NRF (RS-2024-00353991-SPARC/15\%, RS-2023-00274280-HEI/15\%), the KEIT (RS-2025-25453780/15\%), and the KIAT (RS-2025-25460896/15\%), funded by the Korean government.

\section*{AI use statement}

We used generative AI tools to search for literature, edit language, and check and revise mathematical statements and proofs.
The tools also helped us find places where empirical claims needed narrower wording.
The authors checked all cited sources, proof steps, numerical statements and AI-assisted edits against the original papers, experiment records and code.
The authors take responsibility for the final content, including all text, claims, proofs and artifacts produced with AI assistance.

\section*{Ethics statement}

This work trains sequence models on offline data that we collected in simulated locomotion and manipulation environments.
It involves no human subjects and no personally identifiable data, and scripted and learned controllers inside those simulators generated all of the datasets.
We report a limitation of existing in-context agents rather than a new capability.
We are therefore not aware of harmful applications that it enables beyond those already possible with the algorithms we evaluate, and we declare no conflicts of interest.

\section*{Reproducibility statement}
\label{sec:repro}

Appendix~\ref{app:families} defines every task family and its parameter, every split and band boundary, and how each offline dataset was collected.
Appendices~\ref{app:arms} to \ref{app:stats} give the hyperparameters of every variant, the parity checks behind the intervention, and the fitting protocol of each readout and each hand-designed statistic.
Appendices~\ref{app:fullresults} and \ref{app:supporting} give every result in full.
The code, the trained checkpoints, the offline datasets and the aggregate result files are available in a public repository at \repourl.
From the aggregate files, one driver script regenerates every generated table and figure without a checkpoint or a dataset.
Appendix~\ref{app:repro} describes what is released and how each printed number can be traced to the run that produced it.

{\setlength{\bibsep}{6.5pt plus 4pt minus 2pt}

\par\message{^^JBIBEND total=\the\pagetotal\space goal=\the\pagegoal^^J}}

\clearpage
\appendix
\makeatletter
\newcount\app@tries
\newcommand{\appbarrier}{\par\app@tries=8 \app@flush\suppressfloats[t]}
\def\app@flush{%
  \begingroup\let\@elt\relax\xdef\app@pending{\@botlist\@deferlist}\endgroup
  \let\app@next\relax
  \ifx\app@pending\@empty\else
    \ifnum\app@tries=8 \newpage\let\app@next\app@flush
    \else\ifnum\app@tries>\z@ \null\newpage\let\app@next\app@flush
    \else\clearpage\fi\fi
    \advance\app@tries\m@ne
  \fi
  \app@next}
\makeatother
\let\appsection\section
\renewcommand{\section}{\appbarrier\appsection}
\let\appsubsection\subsection
\renewcommand{\subsection}{\appbarrier\appsubsection}
\section{Proofs}
\label{app:proofs}

This appendix states the assumptions of Theorems~\ref{thm:confinement-main} and \ref{thm:affine-main} in full and proves both. The numbering restarts so that each restatement keeps its main-text number.

\setcounter{theorem}{0}
\setcounter{corollary}{0}
\renewcommand{\theHtheorem}{appendix.\arabic{theorem}}
\renewcommand{\theHcorollary}{appendix.\arabic{corollary}}

The two theorems compare two classes of readout under stated conditions. Theorem~\ref{thm:confinement} treats a latent readout as a convex average of training-task parameters plus a bounded residual, and it gives floors on estimation error and on return loss. Theorem~\ref{thm:extrapolation-full} treats a constructed readout, a forward affine fit of a hand-designed average over independent transitions. Neither theorem shows that a trained transformer has the assumed form, and neither shows that statsC implements the analyzed inverse.

\paragraph{Notation.}
Task parameters lie in $\Theta \subseteq \R^{d}$ with the Euclidean norm $\lVert\cdot\rVert$ and inner product $\langle\cdot,\cdot\rangle$.
The $N$ training tasks $\theta_1,\dots,\theta_N$ span the convex hull $H := \hull\{\theta_1,\dots,\theta_N\}$, and the hull distance of a parameter is $d(\theta) := \min_{u \in H} \lVert \theta - u \rVert$.
The bounded evaluation set $\Theta_{\mathrm{ev}}$ contains $H$ and the held-out tasks.
The letter $n$ counts transitions in one context and never counts tasks.

\subsection{Theorem 1, hull confinement}
\label{app:confinement}

For a policy $\pi$ let $J_{\theta}(\pi)$ be its expected return in the MDP with parameter $\theta$, and let $J^{\star}(\theta) := \sup_{\pi} J_{\theta}(\pi)$, assumed finite.
A \emph{prompt} $x_0$ is the block of demonstrations given before the episode starts, and a \emph{context} $x$ is the prompt together with the part of the current episode already seen.
We write $\mathcal{X}_0(\theta) \subseteq \mathcal{X}(\theta)$ for the prompts and contexts that can arise in task $\theta$, and $\thetahat(x) \in \R^{d}$ for the agent's task estimate, the quantity our readouts recover.

\begin{assumption}[Convex readout of the cross-episode path]
\label{ass:kernel}
On every context $x$ the cross-episode path produces a convex combination of the training parameters,
\[
  \thetahat_{\mathrm{att}}(x) \;=\; \sum_{i=1}^{N} w_i(x)\, \theta_i ,
  \qquad w_i(x) \ge 0 , \qquad \sum_{i=1}^{N} w_i(x) = 1 .
\]
\end{assumption}

The proof uses only that the weights are nonnegative and sum to one, so it covers any convex aggregator and not softmax attention alone.
Attention is a kernel smoother over value vectors \citep{tsai2019kernel}, not over task parameters, so the display needs one further step that we assume rather than cite.
That step requires the value attached to a training task and the readout after attention to compose to the identity on training tasks.

\begin{assumption}[Bounded slack from the non-attention path]
\label{ass:slack}
There are functions $\delta, \delta_{\mathrm{out}} : \Theta_{\mathrm{ev}} \to [0,\infty)$ with $\delta_{\mathrm{out}} \le \delta$ such that, for every $\theta \in \Theta_{\mathrm{ev}}$ and $x \in \mathcal{X}(\theta)$,
\[
  \bigl\lVert \thetahat(x) - \thetahat_{\mathrm{att}}(x) \bigr\rVert \;\le\; \delta(\theta) ,
  \qquad\text{and, if } \theta \notin H, \qquad
  \bigl\langle g(\theta), \, \thetahat(x) - \thetahat_{\mathrm{att}}(x) \bigr\rangle \;\le\; \delta_{\mathrm{out}}(\theta) ,
\]
where $g(\theta)$ is the unit outward direction of Lemma~\ref{lem:hull}(iii).
Moreover $\bar{\delta} := \sup_{\theta\in\Theta_{\mathrm{ev}}} \delta(\theta) < \infty$, and $H_{\bar{\delta}} := \{ u \in \R^{d} : \min_{v \in H} \lVert u - v \rVert \le \bar{\delta} \}$.
\end{assumption}

\begin{assumption}[Estimate to policy]
\label{ass:conditioning}
There is a map $\theta' \mapsto \pi_{\theta'}$ such that, for every $\theta\in\Theta_{\mathrm{ev}}$ and $x_0\in\mathcal{X}_0(\theta)$, the agent executes $\pi_{\thetahat(x_0)}$ for the whole episode.
Every return below is finite, $\theta' \mapsto J_{\theta}(\pi_{\theta'})$ is measurable, and $J_{\theta}(\pi_{\thetahat(x_0)})$ is integrable when $x_0$ is random.
\end{assumption}

\begin{assumption}[Absolute suboptimality sharpness near the hull]
\label{ass:sharp}
There is a constant $c > 0$ such that
\[
  J^{\star}(\theta) - J_{\theta}(\pi_{\theta'}) \;\ge\; c \, \lVert \theta - \theta' \rVert
  \qquad \text{for every } \theta \in \Theta_{\mathrm{ev}} \text{ and every } \theta' \in H_{\bar{\delta}} .
\]
\end{assumption}

The constant $c$ belongs to the pair of family and conditioning map, not to the family alone.
Sharpness is required only on $H_{\bar\delta}$, because a linear lower bound need not hold on an unbounded domain, and Theorem~\ref{thm:confinement}(i) keeps the estimate inside $H_{\bar\delta}$.

\begin{lemma}[Confinement and the distance floor]
\label{lem:hull}
Let $\theta \in \Theta$ and let $w_i \ge 0$ with $\sum_i w_i = 1$. Then
(i) $\sum_{i} w_i \theta_i \in H$,
(ii) $\lVert \theta - u \rVert \ge d(\theta)$ for every $u \in H$, with the minimum attained at a unique point $P_H(\theta)$, and
(iii) if $\theta \notin H$ and $g(\theta) := (\theta - P_H(\theta)) / d(\theta)$, then $\lVert g(\theta) \rVert = 1$ and $\langle g(\theta), \, \theta - u \rangle \ge d(\theta)$ for every $u \in H$.
\end{lemma}

\begin{proof}
(i) holds because the convex hull of a finite set is the set of convex combinations of its points.
(ii) $H$ is the continuous image of the compact simplex, so the distance attains its minimum on it, and the minimizer is unique by the projection theorem \citep[\S8.1]{boyd2004}.
(iii) Write $p = P_H(\theta)$. For $u \in H$ and $t \in [0,1]$ the point $p + t(u-p)$ lies in $H$, so $t \mapsto \lVert \theta - p - t(u-p)\rVert^{2}$ is minimized at $t = 0$ and $\langle \theta - p, \, u - p\rangle \le 0$.
Dividing by $d(\theta) > 0$ gives $\langle g, u - p \rangle \le 0$, and therefore
\[
  \langle g, \, \theta - u \rangle
  = \langle g, \, \theta - p \rangle - \langle g, \, u - p \rangle
  \;\ge\; d(\theta) . \qedhere
\]
\end{proof}

Part (iii) says that the error has a component of at least $d(\theta)$ along the outward normal.
That normal matches the reported axis only in one-dimensional or ray-aligned protocols, and on MetaWorld the reported shifted goal axis need not equal $g(\theta)$.

\begin{lemma}[Estimation error to return suboptimality]
\label{lem:return}
Under Assumptions~\ref{ass:conditioning} and \ref{ass:sharp}, if the prompt of an episode in task $\theta$ gives $\thetahat \in H_{\bar{\delta}}$, then $J^{\star}(\theta) - J_{\theta}(\pi_{\thetahat}) \ge c \, \lVert \theta - \thetahat \rVert \ge 0$.
If the prompt is random, then $J^{\star}(\theta) - \mathbb{E}[ J_{\theta}(\pi_{\thetahat}) ] \ge c \, \mathbb{E}[ \lVert \theta - \thetahat \rVert ]$.
\end{lemma}

\begin{proof}
The executed policy is $\pi_{\thetahat}$ by Assumption~\ref{ass:conditioning}, and Assumption~\ref{ass:sharp} with $\theta' = \thetahat$ gives the first inequality.
The second holds because $J^{\star}$ is a supremum, and the expectation form follows by taking expectations over the prompt.
\end{proof}

\begin{theorem}[Hull confinement and its return cost]
\label{thm:confinement}
Assume \ref{ass:kernel}, \ref{ass:slack}, \ref{ass:conditioning} and \ref{ass:sharp}, and let $\theta \in \Theta_{\mathrm{ev}}$. Then the following three statements hold.
\begin{enumerate}
  \item[(i)] \emph{(Confinement.)} For every $x \in \mathcal{X}(\theta)$ we have $\thetahat_{\mathrm{att}}(x) \in H$ and $\thetahat(x) \in H_{\bar{\delta}}$.
  \item[(ii)] \emph{(Estimation floor.)} If $\theta \notin H$ and $g = g(\theta)$, then $\lVert \theta - \thetahat(x) \rVert \ge \langle g, \theta - \thetahat(x) \rangle \ge d(\theta) - \delta_{\mathrm{out}}(\theta)$ for every $x \in \mathcal{X}(\theta)$.
  \item[(iii)] \emph{(Return floor.)} Let $x_0 \in \mathcal{X}_0(\theta)$ be the prompt of an episode in task $\theta$. Then $J^{\star}(\theta) - J_{\theta}(\pi_{\thetahat(x_0)}) \ge c \max\{ 0, d(\theta) - \delta_{\mathrm{out}}(\theta) \}$, and the same bound holds in expectation when the prompt is random.
\end{enumerate}
If $\delta_{\mathrm{out}}(\theta) \le \rho\, d(\theta)$ with $\rho \in [0,1)$, the floor is at least $c\,(1 - \rho)\, d(\theta)$, linear in hull distance.
\end{theorem}

\begin{proof}
(i) The first claim is Lemma~\ref{lem:hull}(i) applied to the weights of Assumption~\ref{ass:kernel}. The second follows because Assumption~\ref{ass:slack} keeps $\thetahat(x)$ within $\bar{\delta}$ of $\thetahat_{\mathrm{att}}(x) \in H$.
(ii) Write $e := \thetahat(x) - \thetahat_{\mathrm{att}}(x)$, so $\langle g, e\rangle \le \delta_{\mathrm{out}}(\theta)$.
Lemma~\ref{lem:hull}(iii) with $u = \thetahat_{\mathrm{att}}(x)$ gives $\langle g, \theta - \thetahat_{\mathrm{att}}(x) \rangle \ge d(\theta)$, and subtracting $\langle g, e\rangle$ gives the right inequality. The left one is Cauchy-Schwarz for a unit $g$.
(iii) By (i) the estimate lies in $H_{\bar{\delta}}$, so Lemma~\ref{lem:return} applies. If $\theta \in H$ the bound is zero, and otherwise (ii) bounds $\lVert \theta - \thetahat(x_0) \rVert$ from below.
The expectation form follows because the lower bound of (ii) holds pointwise, and the proportional case follows by substitution.
\end{proof}

Inside the hull the bound is zero, as it should be, because a convex readout can be exact there. The theorem is informative only while the outward slack stays below the hull distance.

\begin{remark}[What the idealization assumes away]
\label{rem:idealization}
Assumption~\ref{ass:kernel} is exact in one case. If the value attached to a training task is affine in its parameter and the readout after attention inverts that map on training tasks, the composition returns $\sum_i w_i \theta_i$ exactly. Away from that case it is an approximation, and we do not verify it on the trained agents.
Assumption~\ref{ass:slack} holds everything non-convex, namely residual connections, layer normalization and MLP layers. The slack is assumed rather than derived, and the theorem is empty once $\delta_{\mathrm{out}}$ reaches $d$.
Assumption~\ref{ass:conditioning} treats the agent as one conditioned policy, whereas a real agent rereads its context at every step. Action inversion is our empirical stand-in for this assumption.
Assumption~\ref{ass:sharp} holds with $c = T$ in a velocity family with per-step reward $-\lvert v_t - \theta \rvert$, no control cost and targets that can be followed from the first step. Once following a target takes time or effort, $c$ has to be measured.
We measure $c$ only for the statsC surrogate on HalfCheetah-Vel (Appendix~\ref{app:thm1const}). The result is therefore a conditional explanation of the return gaps, not an empirical certificate for them.
\end{remark}

The argument that a convex aggregator cannot leave the convex hull of what it aggregates, and that this limits what it can express, is due to \citet{yan2026} in supervised set-to-scalar regression. We take that argument as given. What is new here is the object, the hull of training-task parameters formed across episodes, and the conclusion, a floor on estimation error and on return loss that grows with hull distance.

\subsection{Theorem 2, an affine readout}
\label{app:affine-setup}

Fix one family. A context $c = (z_1,\dots,z_n)$ is a sequence of transitions collected in task $\theta$ by a fixed prompt-collection policy, with law $D_\theta$.
Let $\phi$ be a fixed per-transition feature map designed by hand for the family, and let
\begin{equation}
\psi(c) \;=\; \frac{1}{n}\sum_{t=1}^{n} \phi(z_t) \;\in\; \R^{m}
\label{eq:statistic}
\end{equation}
be the context statistic. Write $R_H = \max_{u \in H} \lVert u \rVert$, use the operator norm for matrices, and write $M^{+}$ for the Moore-Penrose pseudoinverse and $s_{\min}(M)$ for the smallest singular value.
All contexts have the same length $n$ and use the same $\phi$.

\begin{assumption}[Affine statistic on and off the hull]
\label{ass:affine}
There exist $A \in \R^{m \times d}$ and $b \in \R^{m}$, independent of $\theta$ and $t$, such that
\begin{equation}
\mathbb{E}_{c \sim D_\theta}\!\left[\phi(z_t)\right] \;=\; A\theta + b
\qquad \text{for every } \theta \in \Theta_{\mathrm{ev}} \text{ and every } t \le n,
\label{eq:affine-mean}
\end{equation}
and $A$ has full column rank $d$. Write $\kappa = \lVert A^{+} \rVert = 1/s_{\min}(A)$.
\end{assumption}

\begin{assumption}[Sub-Gaussian context noise]
\label{ass:subgauss}
With $\xi_t = \phi(z_t) - A\theta - b$, there is one $\sigma > 0$ such that $\mathbb{E}\exp(\lambda \langle u, \xi_t\rangle) \leq \exp(\lambda^{2}\sigma^{2}/2)$ for every $\theta \in \Theta_{\mathrm{ev}}$, every $t$, every unit $u \in \R^{m}$ and every $\lambda \in \R$.
\end{assumption}

\begin{assumption}[Independence inside a context]
\label{ass:dep}
For every $\theta\in\Theta_{\mathrm{ev}}$ the transitions $z_1,\dots,z_n$ are independent under $D_\theta$.
\end{assumption}

\begin{assumption}[Calibration design, training tasks only]
\label{ass:design}
For each training task $j$ we hold $K$ contexts $c_{j,k} \sim D_{\theta_j}$, independent across $(j,k)$ and of the evaluation context.
With $u_j = (\theta_j, 1)$ and $G = \frac{1}{N}\sum_{j} u_j u_j^{\top}$, we assume $\gamma := \lambda_{\min}(G) > 0$, so the training tasks affinely span $\R^{d}$.
\end{assumption}

Assumption~\ref{ass:dep} holds when a prompt takes one transition from each of $n$ independent episodes, and it fails for the contiguous five-step prompts of our experiments.
Assumption~\ref{ass:design} needs no off-hull task, which matches our protocol of fitting every readout on training tasks.
With $B = [A, b]$ the readout is fit forward, statistic on parameter, and then inverted,
\begin{equation}
\widehat{B} \;=\; \argmin_{B'} \sum_{j=1}^{N}\sum_{k=1}^{K}
\bigl\lVert \psi(c_{j,k}) - B' u_j \bigr\rVert^{2},
\qquad
\mathcal{R}(c) \;=\; \widehat{A}^{+}\bigl(\psi(c) - \hat{b}\bigr),
\label{eq:readout}
\end{equation}
where $\widehat{A}$ and $\hat{b}$ are the first $d$ columns and the last column of $\widehat{B}$.
A backward fit of $\theta$ on $\psi$ would shrink the estimate toward the training mean, which is why the fit runs forward.

\begin{lemma}[Nets]
\label{lem:nets}
Let $\mathcal{N}$ and $\mathcal{M}$ be $1/4$-nets of the unit spheres of $\R^{m}$ and $\R^{p}$ with at most $9^{m}$ and $9^{p}$ points \citep[Cor.~4.2.13]{vershynin2018}.
Then $\lVert x \rVert \le \frac{4}{3}\max_{v \in \mathcal{N}} \langle x, v\rangle$ for $x \in \R^{m}$, and $\lVert Z \rVert \le 2 \max_{v \in \mathcal{N}, w \in \mathcal{M}} v^{\top} Z w$ for $Z \in \R^{m \times p}$.
\end{lemma}

\begin{proof}
For $x \neq 0$ pick $v \in \mathcal{N}$ within $1/4$ of $x/\lVert x\rVert$, so that $\langle x, v\rangle \ge \frac{3}{4}\lVert x\rVert$.
For $Z$ take unit $x, y$ with $\lVert Z\rVert = y^{\top}Zx$ and net points $w, v$ within $1/4$ of them. Then $y^{\top}Zx \le v^{\top}Zw + \lVert Z\rVert/2$.
\end{proof}

\begin{lemma}[Deviation of the statistic]
\label{lem:stat-iid}
Under Assumptions~\ref{ass:affine}, \ref{ass:subgauss} and \ref{ass:dep}, for any $\eta \in (0,1)$ and $\theta \in \Theta_{\mathrm{ev}}$, with probability at least $1 - \eta$,
\begin{equation}
\bigl\lVert \psi(c) - (A\theta + b) \bigr\rVert \;\leq\; \varepsilon_n(\eta)
\;:=\; 3\sigma\sqrt{\frac{m + \log(1/\eta)}{n}} .
\label{eq:eps-n}
\end{equation}
\end{lemma}

\begin{proof}
Let $\bar{\xi} = \frac{1}{n}\sum_t \xi_t$. For a unit $v$, independence gives $\mathbb{E}\exp(\lambda \langle v, \bar\xi\rangle) \le \exp(\lambda^{2}\sigma^{2}/(2n))$, so $\Pr(\langle v,\bar{\xi}\rangle > s) \leq \exp(-ns^{2}/(2\sigma^{2}))$.
Lemma~\ref{lem:nets} and a union bound over $\mathcal{N}$ give $\lVert \bar\xi \rVert \leq \frac{4}{3}\sigma\sqrt{2(m\log 9 + \log(1/\eta))/n}$ with probability at least $1-\eta$, and $\frac{4}{3}\sqrt{2\log 9} < 3$.
\end{proof}

\begin{lemma}[Least-squares readout]
\label{lem:ls}
Under Assumptions~\ref{ass:affine} to \ref{ass:design}, the minimizer in \eqref{eq:readout} is $\widehat{B} = (\sum_{j,k} \psi(c_{j,k}) u_j^{\top}) S^{-1}$ with $S = NKG$, and for any $\eta' \in (0,1)$, with probability at least $1-\eta'$,
\begin{equation}
\bigl\lVert \widehat{B} - B \bigr\rVert \;\leq\; \varepsilon_B(\eta')
\;:=\; 5\,\sigma \sqrt{\frac{m + d + 1 + \log(1/\eta')}{n N K \gamma}} .
\label{eq:eps-B}
\end{equation}
If also $\kappa\,\varepsilon_B(\eta') \leq 1/2$, then on the same event $\widehat{A}$ has full column rank and $\lVert \widehat{A}^{+} \rVert \leq 2\kappa$.
\end{lemma}

\begin{proof}
The closed form is the normal equations, invertible because $\lambda_{\min}(S) = NK\gamma > 0$, and $\widehat{B} - B = (\sum_{j,k} e_{j,k} u_j^{\top})S^{-1}$ with mean-zero $e_{j,k} = \psi(c_{j,k}) - Bu_j$.
Each $e_{j,k}$ is directionally sub-Gaussian with proxy $\sigma^{2}/n$. For unit $v$ and $w$ the scalar $v^{\top}(\widehat{B}-B)w$ has weights with $\sum_{j,k} (u_j^{\top}S^{-1}w)^{2} = w^{\top}S^{-1}w \le 1/(NK\gamma)$.
Lemma~\ref{lem:nets} and a union bound over both nets give the bound, since $2\sqrt{2\log 9} < 5$.
For the last claim, $\lVert \widehat{A} - A \rVert \leq \varepsilon_B$, so Weyl's inequality gives $s_{\min}(\widehat{A}) \geq s_{\min}(A)/2$.
For adaptive covariates the self-normalized bound of \citet{abbasi2011} can be applied coordinate by coordinate instead.
\end{proof}

\begin{theorem}[Affine readout, error uniform in hull distance up to a calibration term]
\label{thm:extrapolation-full}
Under Assumptions~\ref{ass:affine} to \ref{ass:design}, fix $\eta, \eta' \in (0,1)$ with $\kappa\,\varepsilon_B(\eta') \leq 1/2$.
With probability at least $1-\eta'$ over calibration, every $\theta \in \Theta_{\mathrm{ev}}$ and independent evaluation context $c \sim D_\theta$ satisfy, with probability at least $1-\eta$,
\begin{equation}
\bigl\lVert \mathcal{R}(c) - \theta \bigr\rVert
\;\leq\; 2\kappa\, \varepsilon_n(\eta)
\;+\; 2\kappa\,\varepsilon_B(\eta')\bigl(1 + R_H + d(\theta)\bigr) .
\label{eq:thm2-main}
\end{equation}
\begin{enumerate}
\item[(i)] \emph{(population readout)} For $\mathcal{R}^{\star}(c) = A^{+}(\psi(c)-b)$ no calibration event is needed, and
\begin{equation}
\bigl\lVert \mathcal{R}^{\star}(c) - \theta \bigr\rVert \;\leq\; \kappa\,\varepsilon_n(\eta),
\label{eq:thm2-oracle}
\end{equation}
which does not contain $d(\theta)$.
\item[(ii)] \emph{(fitted readout)} Only the term $2\kappa\varepsilon_B(\eta')\,d(\theta)$ grows with hull distance, and its coefficient $O(\kappa\sigma(nNK\gamma)^{-1/2})$ tends to zero as $K$ grows. It is a coefficient in an error bound, not an empirical slope.
\end{enumerate}
\end{theorem}

\begin{proof}
Work on the calibration event of Lemma~\ref{lem:ls} and the independent evaluation event of Lemma~\ref{lem:stat-iid}.
With $u = (\theta,1)$ and $\bar\xi = \psi(c) - Bu$, and since $\widehat{A}^{+}\widehat{A} = I_d$,
\begin{equation}
\mathcal{R}(c) - \theta
= \widehat{A}^{+}\bigl(Bu - \widehat{B}u + \widehat{A}\theta + \bar\xi\bigr) - \theta
\;=\; \widehat{A}^{+}\bigl[\,\bar\xi + (B - \widehat{B})u\,\bigr].
\label{eq:decomp}
\end{equation}
Taking norms gives $\lVert \mathcal{R}(c) - \theta \rVert \leq 2\kappa( \varepsilon_n(\eta) + \varepsilon_B(\eta')\lVert u \rVert )$, and Lemma~\ref{lem:hull}(ii) gives $\lVert u \rVert \leq 1 + \lVert \theta \rVert \leq 1 + R_H + d(\theta)$.
Claim (i) repeats the argument with $\widehat{B} = B$, and claim (ii) reads the rate off \eqref{eq:eps-B}.
For $T$ evaluation contexts, replacing $\eta$ by $\eta/T$ and taking a union bound changes the bound by a factor logarithmic in $T$.
\end{proof}

\paragraph{Comparing the two bounds.}
With proportional slack, Theorem~\ref{thm:confinement} gives $E_{\mathrm{conf}}(\theta) \ge (1-\rho)\,d(\theta)$, and Theorem~\ref{thm:extrapolation-full} gives $E_{\mathrm{aff}}(\theta) \le a_0 + b_0\,d(\theta)$ with $a_0 = 2\kappa\varepsilon_n(\eta) + 2\kappa\varepsilon_B(\eta')(1+R_H)$ and $b_0 = 2\kappa\varepsilon_B(\eta')$.
The two envelopes separate only if
\begin{equation}
b_0 < 1-\rho
\qquad\text{and}\qquad
d(\theta) > \frac{a_0}{1-\rho-b_0}.
\label{eq:separation}
\end{equation}
We do not estimate $\kappa$, $\sigma$, $\gamma$ or $\rho$ for the trained agents, so Equation~\eqref{eq:separation} is not an empirical claim about our curves.
For tasks with $d(\theta) > \kappa\varepsilon_n(\eta)$ the population readout lies outside $H$, so it is not a convex readout, and the two theorems describe different readout classes rather than conflicting.
Breaking convex aggregation to leave a hull follows \citet{yan2026}, and here the break is a fixed affine map of a designed statistic.

\begin{remark}[What Theorem~\ref{thm:extrapolation-full} does not give]
\label{rem:limits}
The theorem has eight limits, and statsC violates the assumptions behind several of them.
(1) The statistic is designed by an analyst who knows the family, so the theorem concerns what a readout class can express and not what a learner finds.
(2) It bounds the estimate and not behavior. Above the hull on HalfCheetah-Vel the statsC probe follows the target while its achieved speed falls (Table~\ref{tab:swap}), an empirical contrast the theorem does not address.
(3) One noise level $\sigma$ is assumed on and off the hull. If prompts become noisier off the hull, the bound depends on hull distance through $\sigma$.
(4) The affine identity \eqref{eq:affine-mean} is checked on training tasks and asserted beyond them, so it fails if the family changes qualitatively off the hull.
(5) The matrices $A$ and $b$ belong to the pair of family and prompt distribution, so a different collection policy off the hull can change them.
(6) The proof requires independent transitions, while our prompts are contiguous five-step segments. Extending it to dependent prompts needs a separate concentration argument.
(7) The learned statsC module, its jointly trained backbone and its FiLM parameters are not $\mathcal{R}$, and whether a model learns the constructed inverse is a separate question.
(8) The fitted bound keeps a term linear in $d(\theta)$ and none of its constants is estimated here, so we claim no bound that is constant in hull distance for a readout fit from finite data.
\end{remark}

\section{Task families, splits and datasets}
\label{app:families}

\paragraph{Families.}
Each family holds $40$ tasks that share one state space, one action space and a $200$-step horizon, and differ in one low-dimensional parameter $\theta$ (Table~\ref{tab:appfamilies}).
This is a hidden-parameter MDP \citep{doshivelez2016hidden} in which $\theta$ may enter the reward as well as the dynamics.
Eight families are MuJoCo locomotion \citep{todorov2012mujoco} and six are MetaWorld manipulation \citep{yu2020metaworld}.
For the mass and friction families the analysis coordinate is $\log_{1.5}$ of the physical multiplier, and every hull distance and slope uses that coordinate.
On MetaWorld the object starts at its nominal pose and only the goal moves, so the first observation is identical across the tasks of a family.

\begin{table}[!ht]
\caption{\textbf{The fourteen task families.} Each row gives the task parameter, its dimension $d_\theta$, the observation and action dimensions, and the rule that generates the $40$ task parameters. Every family has an episode cap of $200$ steps.}
\label{tab:appfamilies}
\par\vspace{3pt}{\centering\tabstyle\begin{tabular}{@{}llcccL{0.30\linewidth}@{}}
\toprule
Family & Task parameter $\theta$ & $d_\theta$ & $|S|$ & $|A|$ & Grid over the $40$ tasks \\
\midrule
\multicolumn{6}{l}{\emph{Reward-shift families (MuJoCo)}} \\
HalfCheetah-Vel & target forward speed (m/s) & 1 & \phantom{0}20 & \phantom{0}6 & $\theta_i = 0.1 + 0.1\,i$ \\
Ant-Dir & target heading (rad) & 1 & \phantom{0}27 & \phantom{0}8 & $\theta_i = i\pi/20$ \\
Humanoid-Dir & target heading (rad) & 1 & 376 & 17 & $\theta_i = i\pi/20$ \\
Ant-Goal & goal position $(x,y)$ & 2 & \phantom{0}29 & \phantom{0}8 & training goals on two semicircles, held-out goals on a third, see text \\
\addlinespace
\multicolumn{6}{l}{\emph{Dynamics families (MuJoCo)}} \\
Hopper-Mass & $\log_{1.5}$ body mass multiplier & 1 & \phantom{0}11 & \phantom{0}3 & geometric, $1.5^{-2}$ to $1.5^{2}$ \\
Walker-Mass & $\log_{1.5}$ body mass multiplier & 1 & \phantom{0}17 & \phantom{0}6 & geometric, $1.5^{-2}$ to $1.5^{2}$ \\
Hopper-Friction & $\log_{1.5}$ geom friction multiplier & 1 & \phantom{0}11 & \phantom{0}3 & geometric, $1.5^{-2}$ to $1.5^{2}$ \\
Walker-Friction & $\log_{1.5}$ geom friction multiplier & 1 & \phantom{0}17 & \phantom{0}6 & geometric, $1.5^{-2}$ to $1.5^{2}$ \\
\addlinespace
\multicolumn{6}{l}{\emph{Goal-box families (MetaWorld), shifted goal axis in brackets}} \\
reach & goal $(x,y,z)$ [$z$] & 3 & \phantom{0}36 & \phantom{0}4 & farthest-point grid per band \\
reach-wall & goal $(x,y,z)$ [$z$] & 3 & \phantom{0}36 & \phantom{0}4 & farthest-point grid per band \\
push & goal $(x,y,z)$ [$x$] & 3 & \phantom{0}36 & \phantom{0}4 & farthest-point grid per band \\
soccer & goal $(x,y,z)$ [$x$] & 3 & \phantom{0}36 & \phantom{0}4 & farthest-point grid per band \\
pick-place & goal $(x,y,z)$ [$z$] & 3 & \phantom{0}36 & \phantom{0}4 & farthest-point grid per band \\
plate-slide & goal $(x,y,z)$ [$x$] & 3 & \phantom{0}36 & \phantom{0}4 & farthest-point grid per band \\
\bottomrule
\end{tabular}\par}
\end{table}

\paragraph{Splits.}
Every family has $20$ training tasks and two held-out bands of $10$ tasks, except the left-arc band of Ant-Goal described below, and every held-out task lies strictly outside the convex hull of the training parameters (Tables~\ref{tab:appsplits} and~\ref{tab:appsplitsmw}).
The generator and the released files call the near band moderate and the far band extreme.
We recompute $H$ from the $20$ training coordinates and project each held-out coordinate onto it. On MetaWorld this hull is not the box from which the training goals were sampled.
The MetaWorld near band lies just beyond that box along the shifted goal axis, Table~\ref{tab:appmetaworld} gives the shift in centimeters and in success radii, and the SAC expert solves every task in the band.
The MetaWorld far band was dropped from all agent results under a decision fixed before any model was evaluated there, so OOD on MetaWorld means the near band.
Ant-Dir and Humanoid-Dir have a circular parameter, and their far band approaches the opposite edge of the training sector, so we read their near band alone.

\paragraph{Ant-Goal.}
The twenty training goals lie on two half-circles of radius $0.8$ and $1.2$, and the ten near-band goals keep the same angles at radius $1.6$. %
The generator's second band is a short arc just past one end of the training half-circle at radius $1.6$, so we call it the left-arc near band. %
The generator also emits task 30, which duplicates task 29 at the same goal. We exclude task 30 from every Ant-Goal aggregate, so the left-arc near band holds nine tasks, ids 31 to 39. %

\begin{table}[!ht]
\caption{\textbf{Training hull and held-out bands of the MuJoCo families.} The last column gives the distance from the band to the hull in the unit of the family. The mass and friction families are listed in $\log_{1.5}$ of the multiplier.}
\label{tab:appsplits}
\par\vspace{3pt}{\centering\tabstylesmall\begin{tabular}{@{}lL{0.20\linewidth}lL{0.25\linewidth}l@{}}
\toprule
Family (unit) & Training hull & Band & Interval & Distance to the hull \\
\midrule
HalfCheetah-Vel (m/s) & $[1.1, 3.0]$ & near & $[0.6,1.0] \cup [3.1,3.5]$ & 0.1 to 0.5 \\
 &  & far & $[0.1,0.5] \cup [3.6,4.0]$ & 0.6 to 1.0 \\
\addlinespace
Ant-Dir (rad) & $[1.571, 4.555]$ & near & past each edge & 0.157 to 0.785 \\
 &  & far & past each edge & 0.942 to 1.571 \\
\addlinespace
Humanoid-Dir (rad) & $[1.571, 4.555]$ & near & past each edge & 0.157 to 0.785 \\
 &  & far & past each edge & 0.942 to 1.571 \\
\addlinespace
Ant-Goal & convex polygon of the $20$ points at $r\in\{0.8,1.2\}$, $a\in[-\pi/2,\pi/2]$ & near & $r = 1.6$, same sampled angles & 0.4 radial \\
 &  & left arc & $r = 1.6$, left arc at $93.7$ to $123.1$ degrees, $9$ tasks & 0.41 to 0.88 \\
\addlinespace
Hopper/Walker-Mass & $[-0.974, 0.974]$ & near & $\pm[1.077, 1.487]$ & 0.10 to 0.51 \\
 &  & far & $\pm[1.590, 2.000]$ & 0.62 to 1.03 \\
\addlinespace
Hopper/Walker-Friction & $[-0.974, 0.974]$ & near & $\pm[1.077, 1.487]$ & 0.10 to 0.51 \\
 &  & far & $\pm[1.590, 2.000]$ & 0.62 to 1.03 \\
\bottomrule
\end{tabular}\par}
\end{table}

\begin{table}[!ht]
\caption{\textbf{Held-out bands of the MetaWorld families.} The training hull is the convex hull of the $20$ sampled training goals. The interval is the declared band on the shifted goal axis, and the distance is the Euclidean distance in goal space from the band to that hull. The far band is not used.}
\label{tab:appsplitsmw}
\par\vspace{3pt}{\centering\tabstyle\begin{tabular}{@{}lccccc@{}}
\toprule
 &  & \multicolumn{2}{c}{near band} & \multicolumn{2}{c}{far band, not used} \\
\cmidrule(lr){3-4}\cmidrule(lr){5-6}
Family & Axis & interval (m) & distance (cm) & interval (m) & distance (cm) \\
\midrule
reach & $z$ & $[0.135, 0.185]$ & 1.1 to 6.9 & $[0.275, 0.300]$ & 15.1 to 18.2 \\
reach-wall & $z$ & $[0.135, 0.185]$ & 1.1 to 6.8 & $[0.275, 0.300]$ & 15.1 to 17.8 \\
push & $x$ & $[-0.040, 0.010]$ & 1.0 to 6.1 & $[0.075, 0.100]$ & 12.6 to 15.0 \\
soccer & $x$ & $[0.028, 0.055]$ & 8.3 to 11.1 & $[0.075, 0.100]$ & 13.1 to 15.5 \\
pick-place & $z$ & $[0.100, 0.150]$ & 1.1 to 6.5 & $[0.265, 0.300]$ & 17.6 to 21.2 \\
plate-slide & $x$ & $[-0.045, 0.025]$ & 1.0 to 8.0 & $[0.075, 0.100]$ & 13.1 to 15.5 \\
\bottomrule
\end{tabular}\par}
\end{table}

\paragraph{Data and prompts.}
For every task of every family we trained a separate SAC agent \citep{haarnoja2018sac} and recorded rollouts of its checkpoints along its own training run.
The offline data therefore mix behavior of several qualities, as in the mixed datasets of D4RL \citep{fu2020d4rl}, which gives the return token something to condition on.
Held-out tasks were collected by the same script with the same budget, and the per-task SAC actors form the expert bank of action inversion (Appendix~\ref{app:instruments}).
The state normalizer and the constant return-to-go target are computed over training tasks alone and applied unchanged to every task.
The few-shot prompt is a fixed contiguous five-step segment of the task's best expert trajectory, the same in every rollout and readout.
In place of a prompt, mini-DPT receives $100$ transitions drawn independently from the task's own offline data under a fixed per-task seed.
The return-to-go target that accompanies the prompt is part of the protocol and is stated in Appendix~\ref{app:instruments}.

\paragraph{The widened family.}
The widening experiment adds ten virtual training tasks to HalfCheetah-Vel at $\theta = 3.05, 3.10, \ldots, 3.50$ m/s, built by exact reward relabeling of trajectories from tasks at or below $3.0$ m/s \citep{dorfman2021}.
The far band, $\theta \in [3.6, 4.0]$, was never a relabeling source and never enters training, so it is the one band that stays outside the widened hull.
Appendix~\ref{app:supporting} gives the check that makes the relabeling exact.

\section{Implementation of every variant}
\label{app:arms}

Every decoder-only variant shares the data, the optimizer budget and the evaluation protocol of the control (Table~\ref{tab:apphyper}), and Table~\ref{tab:appparams} counts the trainable parameters of each.

\begin{table}[!ht]
\caption{\textbf{Hyperparameters.} The upper block is shared by every decoder-only variant trained here, and the lower block gives what each variant changes.}
\label{tab:apphyper}
\par\vspace{3pt}{\centering\tabstyle\begin{tabular}{@{}lL{0.57\linewidth}@{}}
\toprule
Setting & Value \\
\midrule
\multicolumn{2}{l}{\emph{Shared by every decoder-only variant}} \\
dropout, activation & $0.1$, ReLU \\
batch size, training iterations & $128$, $100\,000$ \\
learning rate, weight decay, warmup steps & $10^{-4}$, $10^{-4}$, $10\,000$ \\
gradient clip & $0.25$ \\
evaluation & $40$ tasks, $5$ episodes per task, every $10$k iterations \\
seeds & $0$ to $5$ (three seeds where a caption says so) \\
\addlinespace
\multicolumn{2}{l}{\emph{Per-variant differences}} \\
Prompt-DT (control) & $3$ layers, width $128$, $1$ head, context $K = 20$, prompt length $5$ \\
statsC & as Prompt-DT, prompt attention masked, code $z = W\phi + b \in \mathbb{R}^{8}$ through FiLM \\
filmB & as statsC, with a single-layer GRU encoder of hidden width $64$ in place of $W\phi + b$ \\
mini-DPT & $4$ layers, width $128$, $1$ head, context of $H = 100$ i.i.d. transitions, linear action head \\
larger variants & layers, width and heads in Table~\ref{tab:appparams}, everything else as their small model \\
\bottomrule
\end{tabular}\par}
\end{table}

\begin{table}[!ht]
\caption{\textbf{Trainable parameter counts of every variant.} The counts cover the floating-point tensors of the saved checkpoint and leave out the causal attention-mask buffers of the GPT-2 backbone, which are not parameters. The last column gives the number of parameters that an intervention variant adds to the control of its family, and for a size variant the ratio to the small model (S) of the same agent.}
\label{tab:appparams}
\par\vspace{3pt}{\centering\tabstyle\begin{tabular}{@{}llcccrl@{}}
\toprule
Family & Variant & Layers & Width & Heads & Parameters & \hdtwol{Relative to}{the small model} \\
\midrule
HalfCheetah-Vel & Prompt-DT (S), control & \phantom{0}3 & 128 & 1 & 657,822 &  \\
 & statsC & \phantom{0}3 & 128 & 1 & 664,752 & 6,930 more \\
 & filmB & \phantom{0}3 & 128 & 1 & 683,110 & 25,288 more \\
 & Prompt-DT-M & \phantom{0}6 & 256 & 4 & 4,864,545 & $7.4\times$ \\
 & Prompt-DT-L & 12 & 512 & 8 & 38,080,551 & $57.9\times$ \\
 & mini-DPT (S) & \phantom{0}4 & 128 & 1 & 800,650 &  \\
 & mini-DPT-M & \phantom{0}8 & 256 & 4 & 6,333,198 & $7.9\times$ \\
\addlinespace
Ant-Dir & Prompt-DT (S), control & \phantom{0}3 & 128 & 1 & 661,287 &  \\
 & statsC & \phantom{0}3 & 128 & 1 & 668,227 & 6,940 more \\
\addlinespace
MetaWorld reach & statsC & \phantom{0}3 & 128 & 1 & 670,162 &  \\
\bottomrule
\end{tabular}\par}
\end{table}

\paragraph{Prompt-DT and mini-DPT.}
Prompt-DT \citep{xu2022promptdt} prepends a trajectory prompt to a Decision Transformer stream \citep{chen2021dt} of returns-to-go, states and actions, and attends over both.
We fork the authors' model and replace its GPT-2 backbone with a self-contained copy, so no result depends on a library version.
mini-DPT follows the Decision-Pretrained Transformer \citep{lee2023dpt}. A query state token follows $H$ context transitions, and the network is trained to output the SAC expert's action at the query state.
For continuous control we use a linear action head under a squared loss and a LayerNorm after the transition embedding. We also supervise every context length from $0$ to $H$ and remove positional embeddings, since the context is an unordered set.

\paragraph{Larger and task-count variants.}
\label{app:scalearms}
\label{app:taskcount}
Prompt-DT-M and Prompt-DT-L change only the size of the backbone, and mini-DPT-M does the same for mini-DPT. They are trained on the same data with the same budget and read under the same protocol, six seeds each.
Prompt-DT-M is trained on HalfCheetah-Vel, Ant-Dir and MetaWorld push, mini-DPT-M on HalfCheetah-Vel and Ant-Dir, and Prompt-DT-L on HalfCheetah-Vel.
The 10-task variants of HalfCheetah-Vel and Ant-Dir train on every other training task, keeping both edge tasks, so their hull and out-of-hull bands are those of the base family. %
The ten in-hull tasks left out form a held-in split, which tests interpolation on tasks no agent trains on.
The 39-task variant of HalfCheetah-Vel adds nineteen training tasks at the midpoints of neighboring training speeds by exact reward relabeling, so its hull is unchanged. %
The added tasks have no SAC expert, so this variant exists for Prompt-DT alone. Both task-count variants are evaluated on the original forty tasks.

\paragraph{statsC and filmB.}
Both variants keep the prompt tokens in place and zero the attention from the main stream to the prompt block, so the only route from prompt to policy is a code $z \in \mathbb{R}^{8}$ injected into every block by FiLM \citep{perez2018film}.
The variant statsC computes $z = W\phi + b$ from a hand-designed statistic $\phi$ of the prompt (Appendix~\ref{app:stats}), and filmB replaces $W\phi + b$ with a learned GRU encoder over the prompt.
Holding $z$ fixed and changing the prompt leaves the output unchanged, and the gradient on the prompt embedding is exactly zero.
Run in its default control mode, the modified trainer reproduces the loss values of a short run and the final checkpoint of the original trainer bit for bit.
The encoder and the modulation heads add parameters outside the backbone. The control has \napParamCtl{} trainable parameters, statsC adds \napExtraStatsC{} and filmB adds \napExtraFilmB{}, so the backbone is identical and the totals differ slightly. %
Every count in this paper is of trainable parameters and excludes the causal attention-mask buffers that the GPT-2 blocks register. %

\paragraph{Classical encoders and Meta-DT.}
The classical encoders are frozen checkpoints of CSRO \citep{gao2023csro}, UNICORN \citep{li2024unicorn} and ER-TRL \citep{ertrl}, three offline meta-RL encoders of the FOCAL and PEARL line \citep{li2021focal,rakelly2019pearl}.
For every task we infer the code from a noise-free offline context, roll out the code-conditioned deterministic policy, and fit a ridge readout from code to parameter on training tasks with leave-one-task-out cross-validation.
Meta-DT \citep{wang2024metadt} fails the eligibility test of Appendix~\ref{app:instruments}, so it is a case study with three seeds and never enters a comparison (Appendix~\ref{app:supporting}).

\section{Readouts, gates and protocol}
\label{app:instruments}

\subsection{Probes}

\paragraph{Rollout-state probe.}
The probe is a ridge regression $\thetahat = Wh + b$ from the residual stream to the task parameter, in the tradition of linear probes for continuous latents \citep{gurnee2024spacetime,li2023emergent}.
Following the discipline of \citet{hewitt2019control}, we fit it on training tasks only and print it next to a control, here the same probe fit on the input to the first block (layer $0$).
Hidden states are logged at the current state token while the agent acts, at every step and every depth.
The regularization is chosen per layer from $\{10^{-3}, \ldots, 100\}$ by five-fold cross-validation split by task, and the reported layer is the one with the best cross-validated $R^2$ on training tasks among layers one and above.
The target is $\log_{1.5}\theta$ for the mass and friction families and $(\cos\theta, \sin\theta)$ for the circular families, converted back by a circular mean.
On Ant-Goal the Prompt-DT probe is fit on states from the offline expert data, which already contain the expert's behavior, so we report it only as an offline-segment reading.
We never quote an $R^2$ pooled over an evaluation split, which mostly reflects the geometry of the split, and we never quote a per-task value, since a task has five episodes.

\paragraph{Fixed-state probes.}
\label{app:fsprobe}
A probe fit on visited states can read the task from those states and from the return-to-go token, which falls each step by a task-dependent reward.
The two fixed-state probes remove both sources, so whatever they recover came from the prompt. Both use the ridge fit and layer choice above.
The first-step probe reads the hidden state at $t = 0$ of acting rollouts under the constant return-to-go target.
At that step neither the observation nor the return-to-go token depends on the task, and on HalfCheetah-Vel the input control of Prompt-DT falls from a cross-validated $R^2$ of \napLzeroFull{} over the full episode to \napLzeroTzero{} at $t = 0$. %
The teacher-forced probe replays one reference trajectory, the best offline trajectory of the middle training task, under the prompts of all forty tasks. %
At each step the agent sees the reference states, the reference actions and the reference return-to-go stream together with the prompt of the evaluated task. Its predicted action is logged and never executed, and no environment is stepped.
For mini-DPT the reference states are the query states and each task's context is drawn as in evaluation.
Under teacher forcing the input tokens of Prompt-DT do not vary across tasks, so its input control reads nothing by construction, while that of mini-DPT measures what the context contains.
Action inversion is not used at $t = 0$ or under teacher forcing, because the experts' actions at a shared state barely separate the tasks.

\paragraph{Windows.}
Each fixed-state probe is fit and read within one window, namely the first step or the first five steps of acting, or the full replay or its first five steps under teacher forcing. %
The canonical window is the teacher-forced replay restricted to $t \le 4$. We chose it after seeing the first results, because the estimate moves farthest there, so it is the window least favorable to our claim.
Table~\ref{tab:appgates} reports all four windows for every family and both agents.

\paragraph{Controls of the teacher-forced probe.}
With the prompt removed, every task presents the same hidden states, so the probe has nothing to read and we print no value. %
While acting, the same control still recovers part of the parameter through the return-to-go token (Table~\ref{tab:appnoprompt}), which is why the canonical window is teacher-forced. %
Replacing the reference by the trajectory of a far-band task at $3.8$ m/s does not move Prompt-DT's estimate past the edge on HalfCheetah-Vel. %
Its full-replay band means above the hull are then \napRefNearAbove{} and \napRefFarAbove{} m/s against true means of $3.3$ and $3.8$ m/s, with a pooled gain of \napRefGain{}. %
The mini-DPT agent keeps its partial reading under the same change, with a pooled gain of \napRefDptGain{} against \napDptGain{} for the training reference. %
On Ant-Dir, Prompt-DT's near-band means under this reference stay inside the sector edges at $\pm$\napSectorEdge{} rad, at \napRefAntBelow{} and \napRefAntAbove{} rad. %

\subsection{Positive control for the fixed-state probe}
\label{app:poscontrol}

The fixed-state probe should be able to read an estimate that does leave the hull, because otherwise the saturation of Prompt-DT could reflect a limit of the probe.
The variant statsC is a natural positive control, because its acting readouts on HalfCheetah-Vel follow the target beyond the hull on the lower side (Table~\ref{tab:swap}).
We apply the first-step and teacher-forced probes to the six statsC checkpoints of HalfCheetah-Vel and of Ant-Dir with the gate and cutoffs used for Prompt-DT.
Before reading any result we recorded one prediction, a pooled gain of at least \ncutExt{} on HalfCheetah-Vel in the canonical window.

\begin{table}[!ht]
\caption{\textbf{Positive control.} Fixed-state probes on statsC with Prompt-DT for reference, six seeds, mean $\pm$ standard deviation. The gain is pooled over the held-out bands on HalfCheetah-Vel and given per side of the training sector on Ant-Dir, as in Table~\ref{tab:fixedstate}. A probe that fails its gate is not read.}
\label{tab:apppositive}
\par\vspace{3pt}{\centering\tabstyle\begin{tabular}{@{}lllccc@{}}
\toprule
Agent & Fixed-state probe & Held-out tasks & Probe $R^2$ & Slope inside & Gain beyond \\
\midrule
\multicolumn{6}{@{}l}{\emph{HalfCheetah-Vel}} \\
\quad statsC & teacher-forced, $t \le 4$ & all bands & \phantom{$-$}1.00 & 1.00\sd{0.00} & \phantom{$-$}1.01\sd{0.00} \\
 & first step, $t = 0$ & all bands & \phantom{$-$}1.00 & 1.00\sd{0.00} & \phantom{$-$}0.99\sd{0.01} \\
 & prompt removed &  & $-$0.03 & \hsna & \hsna \\
\quad Prompt-DT & teacher-forced, $t \le 4$ & all bands & \phantom{$-$}0.96 & 0.99\sd{0.02} & \phantom{$-$}0.06\sd{0.03} \\
 & first step, $t = 0$ & all bands & \phantom{$-$}0.97 & 0.98\sd{0.02} & \phantom{$-$}0.05\sd{0.08} \\
\addlinespace
\multicolumn{6}{@{}l}{\emph{Ant-Dir}} \\
\quad statsC & teacher-forced, $t \le 4$ & near band, below & \phantom{$-$}0.88 & 0.96\sd{0.00} & $-$0.09\sd{0.08} \\
 &  & near band, above &  &  & \phantom{$-$}0.19\sd{0.07} \\
 & first step, $t = 0$ & near band, below & \phantom{$-$}0.92 & 0.99\sd{0.01} & \phantom{$-$}0.25\sd{0.23} \\
 &  & near band, above &  &  & \phantom{$-$}0.33\sd{0.14} \\
 & prompt removed &  & $-$0.01 & \hsna & \hsna \\
\quad Prompt-DT & teacher-forced, $t \le 4$ & near band, below & \phantom{$-$}0.90 & 0.99\sd{0.00} & $-$0.26\sd{0.09} \\
 &  & near band, above &  &  & $-$0.75\sd{0.22} \\
 & first step, $t = 0$ & near band, below & \phantom{$-$}0.89 & 0.99\sd{0.01} & $-$0.37\sd{0.26} \\
 &  & near band, above &  &  & $-$0.80\sd{0.17} \\
\bottomrule
\end{tabular}\par}
\end{table}

The result confirms the prediction (Table~\ref{tab:apppositive}).
On HalfCheetah-Vel the probe of statsC passes its gate, and its pooled gain is \npcHcGain{} in the canonical window and \npcHcFirst{} at the first step, above the cutoff in every seed.
Its far-band means are \npcHcFarBelow{} and \npcHcFarAbove{} m/s against targets of \nhcTrueFarBelow{} and \nhcTrueFarAbove{} m/s, where Prompt-DT reads \nhcPdtFarBelow{} and \nhcPdtFarAbove{} m/s.
With the prompt removed the probe fails its gate, so this reading comes from the prompt.
The code of statsC is an affine function of the prompt statistic and enters every block through an affine modulation, so the hidden state carries the statistic in a form that a linear probe can read.
The control therefore shows that the probe, its gate and the gain can report values beyond the hull under fixed states, and that the saturation of Prompt-DT is not built into the readout.
On Ant-Dir, for which we made no prediction about the cutoffs, the near-band gains of statsC in the canonical window are \npcAdNearBelow{} and \npcAdNearAbove{}, above the \npcAdPdtNearBelow{} and \npcAdPdtNearAbove{} of Prompt-DT but still in the saturation range.
Pooled over both bands, the gain of statsC is \npcAdGain{} against \npcAdPdtGain{} for Prompt-DT, which is a partial recovery.
Table~\ref{tab:apppositiveseeds} gives the pooled gain of each seed.

\begin{table}[!ht]
\caption{\textbf{Pooled canonical-window gain of each seed in the positive control}, with the mean and standard deviation over the six seeds.}
\label{tab:apppositiveseeds}
\par\vspace{3pt}{\centering\tabstyle\begin{tabular}{@{}lccccccc@{}}
\toprule
Agent & seed 0 & seed 1 & seed 2 & seed 3 & seed 4 & seed 5 & mean \\
\midrule
\multicolumn{8}{@{}l}{\emph{HalfCheetah-Vel}} \\
\quad statsC & 1.01 & \phantom{$-$}1.01 & 1.01 & \phantom{$-$}1.01 & 1.01 & 1.01 & 1.01\sd{0.00} \\
\quad Prompt-DT & 0.03 & \phantom{$-$}0.11 & 0.08 & \phantom{$-$}0.04 & 0.06 & 0.03 & 0.06\sd{0.03} \\
\addlinespace
\multicolumn{8}{@{}l}{\emph{Ant-Dir}} \\
\quad statsC & 0.51 & \phantom{$-$}0.51 & 0.63 & \phantom{$-$}0.61 & 0.53 & 0.61 & 0.57\sd{0.05} \\
\quad Prompt-DT & 0.08 & $-$0.11 & 0.75 & $-$0.24 & 0.24 & 0.18 & 0.15\sd{0.31} \\
\bottomrule
\end{tabular}\par}
\end{table}

\subsection{Action inversion and behavior}

Inversion compares the emitted action with the deterministic actions of all forty per-task SAC experts at the same state.
The hard estimate is the parameter of the nearest expert, and the soft estimate weights the forty parameters by $\exp(-\|a_t - a^*_j(s_t)\|^2 / \tau)$, with $\tau$ chosen on training-task steps.
Where the chosen $\tau$ reaches the top of its grid, the soft estimate equals the prior mean, so we exclude it.
Before any estimate we roll out one expert in the real environment and check its return against its learning curve, which catches a misloaded expert bank.

The behavioral readout asks what the body did. On HalfCheetah-Vel it is the achieved forward speed, observation index $8$ averaged over $t \geq 100$, which tracks the target on expert data with correlation \napSpeedCorr{}. %
On Ant-Dir it is the heading of the mean velocity, observation indices $13$ and $14$, which is within \napAntDirErr{} degrees of the true heading on expert rollouts. %
The same construction on Humanoid-Dir is off by \napHumErr{} degrees on expert rollouts, so Humanoid-Dir is excluded from every conclusion and appears only as an observation. %
On MetaWorld the readout is a statistic along the shifted goal axis, the hand height near the goal for the two reach families and the late object position for the others.
Even on expert data this statistic correlates with the goal only between \napMWCorrMin{} and \napMWCorrMax{}, so we never read it against the identity line. %
We report it instead as the signed gap to the SAC expert on the same statistic.

\subsection{Gates}

A readout that cannot recover the parameter on training tasks cannot be trusted beyond them, so we fixed two gates in advance. %
A probe passes at a cross-validated $R^2$ of at least $0.70$ on training tasks, and inversion passes at a top-1 identification rate of at least $0.70$.
An agent is read only if its training-task return, scaled so that a random policy scores zero and the expert one, reaches $0.80$.
A value in $[0.60, 0.70)$ is near the gate, and its slopes, band means and gains are never read as results.
Table~\ref{tab:appattain} applies the gates to the acting readouts and Table~\ref{tab:appgates} to the fixed-state probe, each for all fourteen families and both agents.
Near-gate cells carry a mark in Table~\ref{tab:appgates} and in Table~\ref{tab:appclassical8}.

\paragraph{Coverage of the Prompt-DT probe.}
Prompt-DT's fixed-state probe passes its gate on three families only, HalfCheetah-Vel, Ant-Dir and Ant-Goal. %
It passes no window on Humanoid-Dir, on the four mass and friction families or on any MetaWorld family, so our claims about Prompt-DT's estimate rest on three families.
Over both agents ten cells in seven families pass in the canonical window, and two of them, mini-DPT on Walker-Mass and on push, pass in that window alone. %
Under the acting readouts (Table~\ref{tab:appattain}) only three families have a passing readout. In the other eleven families the acting band means are observations, not measured saturation.
On MetaWorld, Prompt-DT is read by success rate and the behavioral gap alone.

\begin{table}[!ht]
\caption{\textbf{Readout quality on training tasks}, few-shot prompts, six seeds. Bold marks a readout that clears the $0.70$ gate. The input control is the same probe at layer $0$ and is never marked. Three decimals are kept so that a value just under the gate does not print as the gate.}
\label{tab:appattain}
\par\vspace{3pt}{\centering\tabstyle\begin{tabular}{@{}lccccccl@{}}
\toprule
 & \multicolumn{3}{c}{Prompt-DT} & \multicolumn{3}{c}{mini-DPT} & \\
\cmidrule(lr){2-4}\cmidrule(lr){5-7}
Family & inversion & probe & \hdtwo{input}{control} & inversion & probe & \hdtwo{input}{control} & Verdict \\
\midrule
HalfCheetah-Vel & \textbf{0.909} & \phantom{$-$}\textbf{0.961} & \phantom{$-$}0.897 & \textbf{0.933} & \phantom{$-$}\textbf{0.919} & \phantom{$-$}0.836 & both pass \\
Ant-Goal & 0.559 & \phantom{$-$}\textbf{0.920} & \phantom{$-$}0.647 & \textbf{0.908} & \phantom{$-$}0.607 & \phantom{$-$}0.422 & one readout each \\
Ant-Dir & 0.661 & \phantom{$-$}\textbf{0.829} & \phantom{$-$}0.619 & 0.692 & \phantom{$-$}\textbf{0.727} & \phantom{$-$}0.595 & probe for both \\
Humanoid-Dir & 0.148 & \phantom{$-$}0.461 & \phantom{$-$}0.190 & 0.224 & \phantom{$-$}0.555 & \phantom{$-$}0.005 & no readout passes \\
Hopper-Mass & 0.182 & \phantom{$-$}0.140 & $-$0.009 & 0.212 & \phantom{$-$}0.697 & $-$0.062 & no readout passes \\
Walker-Mass & 0.407 & \phantom{$-$}0.287 & \phantom{$-$}0.149 & 0.472 & \phantom{$-$}0.444 & \phantom{$-$}0.017 & no readout passes \\
\bottomrule
\end{tabular}\par}
\end{table}

\begin{table}[!ht]
\caption{\textbf{Which fixed-state window passes the probe gate, for every family and agent.} Cross-validated $R^2$ of the fixed-state probe on training tasks, mean over six seeds, at the first step and the first five steps of acting rollouts and under teacher forcing over the full episode and over its first five steps, the canonical window. Bold marks a pass, $R^2 \geq 0.70$. A superscript $\sim$ marks a near-gate value, $0.60 \leq R^2 < 0.70$, which is never read as a result, and the remaining cells fail.}
\label{tab:appgates}
\par\vspace{3pt}{\centering\tabstyle\begin{tabular}{@{}lcccccccc@{}}
\toprule
 & \multicolumn{4}{c}{Prompt-DT} & \multicolumn{4}{c}{mini-DPT} \\
\cmidrule(lr){2-5}\cmidrule(lr){6-9}
 & \multicolumn{2}{c}{first steps} & \multicolumn{2}{c}{teacher-forced} & \multicolumn{2}{c}{first steps} & \multicolumn{2}{c}{teacher-forced} \\
\cmidrule(lr){2-3}\cmidrule(lr){4-5}\cmidrule(lr){6-7}\cmidrule(lr){8-9}
Family & $t=0$ & $t \leq 4$ & full & $t \leq 4$ & $t=0$ & $t \leq 4$ & full & $t \leq 4$ \\
\midrule
HalfCheetah-Vel & \phantom{$-$}\textbf{0.97} & \phantom{$-$}\textbf{0.96} & \phantom{$-$}\textbf{0.91} & \phantom{$-$}\textbf{0.96} & \textbf{0.95} & \textbf{0.94} & \phantom{$-$}\textbf{0.97} & \textbf{0.96} \\
Ant-Dir & \phantom{$-$}\textbf{0.89} & \phantom{$-$}\textbf{0.88} & \phantom{$-$}\textbf{0.85} & \phantom{$-$}\textbf{0.90} & \textbf{0.85} & \textbf{0.87} & \phantom{$-$}\textbf{0.80} & \textbf{0.89} \\
Ant-Goal & \phantom{$-$}\textbf{0.98} & \phantom{$-$}\textbf{0.96} & \phantom{$-$}\textbf{0.92} & \phantom{$-$}\textbf{0.98} & \textbf{0.73} & \textbf{0.75} & \phantom{$-$}\textbf{0.86} & \textbf{0.84} \\
Humanoid-Dir & \phantom{$-$}0.54 & \phantom{$-$}0.54 & \phantom{$-$}0.46 & \phantom{$-$}0.51 & 0.57 & 0.59 & \phantom{$-$}0.59 & 0.60\rlap{$^{\sim}$} \\
\addlinespace
Hopper-Mass & \phantom{$-$}0.18 & \phantom{$-$}0.12 & \phantom{$-$}0.12 & \phantom{$-$}0.24 & \textbf{0.78} & \textbf{0.77} & \phantom{$-$}\textbf{0.77} & \textbf{0.81} \\
\bottomrule
\end{tabular}\par}
\end{table}

\subsection{Return-to-go targets}

Prompt-DT reads a return-to-go token at every step, so the target written into it is part of the protocol. %
The main acting rollouts used each task's own SAC expert return as the target, held-out tasks included, so the target varied with the task. %
The acting rollouts new to the revision, including the first-step probe and the size and task-count sweeps, use one constant target per family, the mean expert return of its training tasks. %
The teacher-forced replay uses the reference task's expert return for every prompt.
On HalfCheetah-Vel the two acting targets give slopes and band means within \napRtgSlope{} of each other and per-band gains within \napRtgGain{}, and the two teacher-forced targets agree within \napRtgTF{} (Tables~\ref{tab:apprtg} and~\ref{tab:apprtgtf}). %
mini-DPT has no return token. Every caption names its target, and no table mixes the two acting targets.

\subsection{Statistical conventions}

Each task has five evaluation episodes, so we report only band means and split means, never per-task values.
A band mean averages over the steps of the window, the episodes or prompts of each task and the tasks of the band.
Every $\pm$ is the population standard deviation, with ddof $0$, of per-seed band means across six seeds, unless a caption names three seeds. %
The pooled gain is a ratio of sums over all out-of-hull tasks of a family, not a mean of per-band gains. %
For the circular families we report near-band means and near-band gains only, because their far band reaches the opposite edge of the training sector. %

\section{The hand-designed statistics of the intervention}
\label{app:stats}

The intervention replaces learned prompt aggregation with an affine map of a statistic $\phi$ designed from each family's reward and observation layout.
It shows what a supplied statistic can pass to the policy of a separately trained agent. It is not a deployable method, not a causal test of attention and not the inverse analyzed in Theorem~\ref{thm:affine-main}.

\paragraph{The statistics.}
On HalfCheetah-Vel $\phi$ is the mean of observation index $8$, the forward speed, over the valid prompt steps.
On Ant-Dir it is the mean of observation indices $13$ and $14$, a velocity vector whose angle is a nonlinear function of it, so Theorem~\ref{thm:affine-main} does not cover this statistic.
On Ant-Goal it is the torso position weighted by $\mathrm{softmax}(r_t/\tau)$ with $\tau = 0.5$, which concentrates on the steps closest to the goal and is again not an average of a fixed per-step feature.
On Humanoid-Dir and MetaWorld it is the mean of observation coordinates chosen by a search on training tasks alone, for example the hand or object coordinates on MetaWorld.
On the mass and friction families, whose parameter is not in the observation, it is a mean state response on coordinates chosen by the same search.

\paragraph{The screen is post hoc.}
Before any variant was trained, each statistic was screened by fitting the affine map on training tasks and evaluating it on the held-out bands.
The held-out bands therefore influenced which statistics and families entered the intervention, although they never entered gradient training.
A later audit found errors in the screen, so Table~\ref{tab:appprecheck} gives a corrected screen computed after the runs, not the exact rule that selected them.
The corrected rule takes the coordinate along which the held-out mean moves most and counts a held-out task as crossing when its estimate passes the corresponding end of the training tasks' range in the direction of the true coordinate.
A pass also requires the normalized error of the crossing coordinate to stay below one, with the shortest angular error on the circular families.
The statistic uses no model output, so a crossing rate describes the statistic and the family and not any agent.

\begin{table}[!ht]
\caption{\textbf{Corrected model-free screen of the hand-designed statistics.} The original screen preceded variant training, and these corrected rates were computed afterwards. The crossing rate is the fraction of held-out tasks whose statistic-based estimate crosses the corresponding endpoint of the training hull, projected on the selected coordinate, in the direction of the true coordinate. Crossing that supporting plane certifies leaving the hull, but the rate is a one-axis sufficient test and not a Euclidean hull distance. Bold marks crossing rates of at least $0.80$. The outcome also applies the normalized-error condition stated in the text and separates the corrected verdict from a retained historical run.}
\label{tab:appprecheck}
\par\vspace{3pt}{\centering\tabstylesmall\begin{tabular}{@{}llccl@{}}
\toprule
 &  & \multicolumn{2}{c}{crossing rate} & \\
\cmidrule(lr){3-4}
Family & Statistic $\phi$ & near band & far band & Outcome \\
\midrule
HalfCheetah-Vel & mean forward speed & \textbf{1.00} & \textbf{1.00} & kept \\
Ant-Dir & mean velocity vector & \textbf{0.90} & \textbf{0.80} & passes on the near band \\
Ant-Goal & reward-weighted position & 0.50 & \textbf{1.00} & marginal, run retained \\
Humanoid-Dir & mean of two observation dims & 0.10 & 0.00 & excluded \\
MetaWorld reach & mean of selected coordinates & \textbf{0.80} & \textbf{1.00} & kept \\
MetaWorld reach-wall & mean of selected coordinates & \textbf{0.90} & \textbf{1.00} & kept \\
MetaWorld pick-place & mean of selected coordinates & \textbf{0.80} & \textbf{1.00} & kept \\
MetaWorld soccer & mean of selected coordinates & \textbf{1.00} & \textbf{1.00} & kept \\
MetaWorld plate-slide & mean of selected coordinates & \textbf{0.80} & \textbf{1.00} & kept \\
MetaWorld push & mean of selected coordinates & 0.00 & 0.00 & excluded \\
Hopper/Walker-Mass & mean state response & 0.00 & 0.00 & excluded \\
Hopper/Walker-Friction & mean state response & 0.00 & 0.00 & excluded \\
\bottomrule
\end{tabular}\par}
\end{table}

\paragraph{Exclusions.}
The corrected screen excludes six families. On Humanoid-Dir the statistic fails once the circular prediction is unwrapped correctly, and its completed run supports no conclusion.
On push the selected statistic never crosses, which rejects that summary and not the family.
On the four mass and friction families no summary we tried crosses, including per-action response ratios and prompts of up to whole trajectories, which suggests that expert prompts excite the dynamics too little.
These negative results bound the statistics we tried and do not show that dynamics parameters cannot be identified from demonstrations.
The negative control of Appendix~\ref{app:negctrl} trains statsC on the five excluded families other than Humanoid-Dir and tests whether the post hoc choice of families favored the result.

\section{Full results}
\label{app:fullresults}

\subsection{Band means behind the main tables}
\label{app:bandmeans}

Tables~\ref{tab:fixedstate} and~\ref{tab:snapgrid} give one gain per row, and this section gives the band means behind those gains.
Table~\ref{tab:appfixedstate} lists the mean target and the mean estimate of the fixed-state probe on the far band of each family with a scalar parameter, and on the near band of Ant-Dir.
Table~\ref{tab:appinputcontrol} gives the input control of that probe, which measures how much of the parameter the input already holds (Appendix~\ref{app:instruments}).
Table~\ref{tab:appfixedmw} gives the MetaWorld displacement from the edge of the training goal box and the share of held-out tasks whose estimate lies beyond that edge.
Tables~\ref{tab:appbehavior} and~\ref{tab:appbehslopes} give the band means of action inversion and of the achieved speed or heading, and the HalfCheetah-Vel slopes on each side of the hull.

\begin{table}[!ht]
\caption{\textbf{Band means of the fixed-state probe behind Table~\ref{tab:fixedstate}.} Teacher-forced probe, canonical window, constant return-to-go target. The target is the mean task parameter of the band and the estimate is the mean probe estimate there. Six seeds, mean $\pm$ standard deviation.}
\label{tab:appfixedstate}
\par\vspace{3pt}{\centering\tabstyle\begin{tabular}{@{}lllcc@{}}
\toprule
Family (unit) & Agent & Held-out band & Target & Estimate \\
\midrule
HalfCheetah-Vel (m/s) & Prompt-DT & far band, below & \phantom{$-$}0.30 & \phantom{$-$}1.09\sd{0.05} \\
 &  & far band, above & \phantom{$-$}3.80 & \phantom{$-$}3.15\sd{0.05} \\
 & mini-DPT & far band, below & \phantom{$-$}0.30 & \phantom{$-$}0.57\sd{0.09} \\
 &  & far band, above & \phantom{$-$}3.80 & \phantom{$-$}3.27\sd{0.06} \\
\addlinespace
Ant-Dir (rad) & Prompt-DT & near band, below & $-$1.96 & $-$1.37\sd{0.04} \\
 &  & near band, above & \phantom{$-$}1.96 & \phantom{$-$}1.14\sd{0.10} \\
 & mini-DPT & near band, below & $-$1.96 & $-$1.62\sd{0.14} \\
 &  & near band, above & \phantom{$-$}1.96 & \phantom{$-$}1.61\sd{0.11} \\
\addlinespace
Hopper-Mass ($\log_{1.5}$) & mini-DPT & far band, below & $-$1.79 & $-$1.06\sd{0.06} \\
 &  & far band, above & \phantom{$-$}1.79 & \phantom{$-$}1.12\sd{0.09} \\
\addlinespace
Walker-Mass ($\log_{1.5}$) & mini-DPT & far band, below & $-$1.79 & $-$0.46\sd{0.03} \\
 &  & far band, above & \phantom{$-$}1.79 & \phantom{$-$}0.75\sd{0.15} \\
\bottomrule
\end{tabular}\par}
\end{table}

\begin{table}[!ht]
\caption{\textbf{Input control of the fixed-state probe.} Cross-validated $R^2$ on training tasks of the canonical-window probe and of the same probe fit on the input tokens. Under teacher forcing the input tokens of Prompt-DT do not vary with the task, so its input control is not defined.}
\label{tab:appinputcontrol}
\par\vspace{3pt}{\centering\tabstyle\begin{tabular}{@{}llcc@{}}
\toprule
Family & Agent & Probe $R^2$ & Input control $R^2$ \\
\midrule
HalfCheetah-Vel & Prompt-DT & 0.96 & \hsna \\
 & mini-DPT & 0.96 & \phantom{$-$}0.92 \\
Ant-Dir & Prompt-DT & 0.90 & \hsna \\
 & mini-DPT & 0.89 & \phantom{$-$}0.51 \\
Ant-Goal & Prompt-DT & 0.98 & \hsna \\
 & mini-DPT & 0.84 & \phantom{$-$}0.63 \\
Hopper-Mass & mini-DPT & 0.81 & \phantom{$-$}0.19 \\
Walker-Mass & mini-DPT & 0.71 & $-$0.67 \\
MetaWorld push & mini-DPT & 0.72 & $-$0.08 \\
MetaWorld plate-slide & mini-DPT & 0.78 & \phantom{$-$}0.27 \\
\bottomrule
\end{tabular}\par}
\end{table}

\begin{table}[!ht]
\caption{\textbf{MetaWorld displacement behind Table~\ref{tab:fixedstate}.} Displacement of the held-out band from the edge of the training goal box along the shifted goal axis, for the target and for the probe estimate, and the share of held-out tasks whose estimate lies beyond that edge. Six seeds, mean $\pm$ standard deviation.}
\label{tab:appfixedmw}
\par\vspace{3pt}{\centering\tabstyle\begin{tabular}{@{}llccc@{}}
\toprule
Family & Agent & \hdtwo{Target}{(cm)} & \hdtwo{Estimate}{(cm)} & \hdtwo{Estimates}{beyond the edge} \\
\midrule
MetaWorld push & mini-DPT & 3.6 & $-$0.8\sd{0.3} & 0.38\sd{0.07} \\
MetaWorld plate-slide & mini-DPT & 4.6 & $-$0.1\sd{0.2} & 0.42\sd{0.21} \\
\bottomrule
\end{tabular}
\par}
\end{table}

\begin{table}[!ht]
\caption{\textbf{Band means of the behavioral readouts behind Table~\ref{tab:snapgrid}.} Each task's own return-to-go target. The target is the mean task parameter of the band, and for Ant-Goal the goal radius. Six seeds, mean $\pm$ standard deviation.}
\label{tab:appbehavior}
\par\vspace{3pt}{\centering\tabstyle\begin{tabular}{@{}llllcc@{}}
\toprule
Family (unit) & Agent & Readout & Held-out band & Target & Estimate \\
\midrule
HalfCheetah-Vel (m/s) & Prompt-DT & action inversion & far band, below & \phantom{$-$}0.30 & \phantom{$-$}1.13\sd{0.06} \\
 &  &  & far band, above & \phantom{$-$}3.80 & \phantom{$-$}2.99\sd{0.02} \\
 &  & achieved speed & far band, below & \phantom{$-$}0.30 & \phantom{$-$}1.16\sd{0.07} \\
 &  &  & far band, above & \phantom{$-$}3.80 & \phantom{$-$}2.99\sd{0.02} \\
 & mini-DPT & action inversion & far band, below & \phantom{$-$}0.30 & \phantom{$-$}0.67\sd{0.10} \\
 &  &  & far band, above & \phantom{$-$}3.80 & \phantom{$-$}3.37\sd{0.04} \\
 &  & achieved speed & far band, below & \phantom{$-$}0.30 & \phantom{$-$}0.55\sd{0.25} \\
 &  &  & far band, above & \phantom{$-$}3.80 & \phantom{$-$}3.39\sd{0.05} \\
\addlinespace
Ant-Dir (rad) & Prompt-DT & action inversion & near band, below & $-$1.96 & $-$1.50\sd{0.03} \\
 &  &  & near band, above & \phantom{$-$}1.96 & \phantom{$-$}1.20\sd{0.04} \\
 &  & achieved heading & near band, below & $-$1.96 & $-$1.38\sd{0.09} \\
 &  &  & near band, above & \phantom{$-$}1.96 & \phantom{$-$}1.19\sd{0.06} \\
 & mini-DPT & action inversion & near band, below & $-$1.96 & $-$1.57\sd{0.02} \\
 &  &  & near band, above & \phantom{$-$}1.96 & \phantom{$-$}1.48\sd{0.04} \\
 &  & achieved heading & near band, below & $-$1.96 & $-$1.36\sd{0.12} \\
 &  &  & near band, above & \phantom{$-$}1.96 & \phantom{$-$}1.60\sd{0.08} \\
\addlinespace
Ant-Goal (radius) & Prompt-DT & action inversion & near band & \phantom{$-$}1.60 & \phantom{$-$}1.03\sd{0.03} \\
 &  &  & left-arc band & \phantom{$-$}1.60 & \phantom{$-$}0.98\sd{0.02} \\
 & mini-DPT & action inversion & near band & \phantom{$-$}1.60 & \phantom{$-$}1.10\sd{0.02} \\
 &  &  & left-arc band & \phantom{$-$}1.60 & \phantom{$-$}1.11\sd{0.04} \\
\bottomrule
\end{tabular}\par}
\end{table}

\begin{table}[!ht]
\caption{\textbf{Slopes of the behavioral readouts on HalfCheetah-Vel}, inside the hull and on each side of it. Each task's own return-to-go target. Six seeds, mean $\pm$ standard deviation.}
\label{tab:appbehslopes}
\par\vspace{3pt}{\centering\tabstyle\begin{tabular}{@{}llccc@{}}
\toprule
Agent & Readout & \hdtwo{Slope}{inside the hull} & \hdtwo{Slope}{below the hull} & \hdtwo{Slope}{above the hull} \\
\midrule
Prompt-DT & action inversion & 1.01\sd{0.00} & \phantom{$-$}0.00\sd{0.07} & 0.15\sd{0.03} \\
 & achieved speed & 1.01\sd{0.01} & $-$0.01\sd{0.07} & 0.12\sd{0.02} \\
mini-DPT & action inversion & 1.02\sd{0.01} & \phantom{$-$}0.50\sd{0.16} & 0.45\sd{0.04} \\
 & achieved speed & 1.05\sd{0.02} & \phantom{$-$}0.62\sd{0.30} & 0.38\sd{0.05} \\
\bottomrule
\end{tabular}\par}
\end{table}

\subsection{Return and MetaWorld behavior on every family}

Return depends on no readout, so Tables~\ref{tab:appreturns} and~\ref{tab:appreturnsmw} give it for every family, with the SAC expert on the same splits as a reference.
On MetaWorld and on the mass and friction families the expert's return is nearly flat across splits, so the drop beyond the hull belongs to the agents and not to the tasks.
Table~\ref{tab:appmetaworld} gives MetaWorld success and the expert-relative gap on training and held-out tasks, and the goal shift of the held-out band beyond the training box.
In families where no readout passes its gate, the drop in return shows that the agents fail there but does not show saturation.

\begin{table}[!ht]
\caption{\textbf{Band-mean return on the MuJoCo families}, few-shot prompts, each task's own return-to-go target. Bold marks the higher return of the two agents within a band, and the expert row is the SAC expert on the same tasks. Six seeds, mean $\pm$ standard deviation.}
\label{tab:appreturns}
\par\vspace{3pt}{\centering\tabstyle\begin{tabular}{@{}llccc@{}}
\toprule
Family & Agent & Training tasks & Near band & Far band \\
\midrule
HalfCheetah-Vel & Prompt-DT & \phantom{0}$-$28\sd{1\phantom{0}} & \phantom{00}$-$92\sd{2\phantom{0}} & \phantom{0}$-$185\sd{6\phantom{0}} \\
 & mini-DPT & \phantom{0}$-$\textbf{27}\sd{1\phantom{0}} & \phantom{00}$-$\textbf{52}\sd{6\phantom{0}} & \phantom{0}$-$\textbf{104}\sd{6\phantom{0}} \\
 & SAC expert & \phantom{0}$-$22\phantom{\sd{00}} & \phantom{00}$-$26\phantom{\sd{00}} & \phantom{00}$-$32\phantom{\sd{00}} \\
\addlinespace
Ant-Goal & Prompt-DT & \phantom{0}$-$96\sd{2\phantom{0}} & \phantom{0}$-$180\sd{6\phantom{0}} & \phantom{0}$-$266\sd{13} \\
 & mini-DPT & \phantom{0}$-$\textbf{72}\sd{3\phantom{0}} & \phantom{0}$-$\textbf{172}\sd{6\phantom{0}} & \phantom{0}$-$\textbf{218}\sd{9\phantom{0}} \\
 & SAC expert & \phantom{0}$-$59\phantom{\sd{00}} & \phantom{00}$-$78\phantom{\sd{00}} & \phantom{00}$-$82\phantom{\sd{00}} \\
\addlinespace
Ant-Dir & Prompt-DT & \phantom{$-$}877\sd{16} & \phantom{0}\phantom{$-$}638\sd{28} & \phantom{00}\phantom{$-$}86\sd{22} \\
\bottomrule
\end{tabular}\par}
\end{table}

\begin{table}[!ht]
\caption{\textbf{Band-mean return on the MetaWorld families}, read as Table~\ref{tab:appreturns}. MetaWorld has one held-out band.}
\label{tab:appreturnsmw}
\par\vspace{3pt}{\centering\tabstyle\begin{tabular}{@{}llcc@{}}
\toprule
Family & Agent & Training tasks & Held-out band \\
\midrule
reach & Prompt-DT & \textbf{1831}\sd{6\phantom{0}} & \textbf{1598}\sd{38\phantom{0}} \\
 & mini-DPT & 1240\sd{69} & 1158\sd{187} \\
 & SAC expert & 1858\phantom{\sd{00}} & 1856\phantom{\sd{000}} \\
\addlinespace
reach-wall & Prompt-DT & \textbf{1741}\sd{39} & \textbf{1600}\sd{48\phantom{0}} \\
 & mini-DPT & 1381\sd{29} & 1102\sd{93\phantom{0}} \\
 & SAC expert & 1837\phantom{\sd{00}} & 1842\phantom{\sd{000}} \\
\addlinespace
push & Prompt-DT & \textbf{1473}\sd{47} & \phantom{0}\textbf{930}\sd{71\phantom{0}} \\
 & mini-DPT & 1451\sd{67} & \phantom{0}672\sd{123} \\
 & SAC expert & 1651\phantom{\sd{00}} & 1653\phantom{\sd{000}} \\
\addlinespace
soccer & Prompt-DT & 1096\sd{71} & \phantom{0}199\sd{77\phantom{0}} \\
 & mini-DPT & \textbf{1171}\sd{64} & \phantom{0}\textbf{277}\sd{69\phantom{0}} \\
 & SAC expert & 1574\phantom{\sd{00}} & 1631\phantom{\sd{000}} \\
\addlinespace
pick-place & Prompt-DT & 1430\sd{53} & \phantom{0}990\sd{90\phantom{0}} \\
 & mini-DPT & \textbf{1519}\sd{53} & \textbf{1268}\sd{61\phantom{0}} \\
 & SAC expert & 1599\phantom{\sd{00}} & 1590\phantom{\sd{000}} \\
\addlinespace
plate-slide & Prompt-DT & 1656\sd{4\phantom{0}} & 1266\sd{89\phantom{0}} \\
 & mini-DPT & \textbf{1664}\sd{3\phantom{0}} & \textbf{1494}\sd{63\phantom{0}} \\
 & SAC expert & 1678\phantom{\sd{00}} & 1678\phantom{\sd{000}} \\
\bottomrule
\end{tabular}\par}
\end{table}

\begin{table}[!ht]
\caption{\textbf{Where no probe passes, behavior stops short of the expert.} MetaWorld, main rollouts with each task's own return-to-go target. The goal shift is the displacement of the held-out band beyond the training goal box, in centimeters and in success radii. The gap is the expert-relative gap along the shifted goal axis, negative when the agent stops short. The expert succeeds on every task. Six seeds, mean $\pm$ standard deviation.}
\label{tab:appmetaworld}
\par\vspace{3pt}{\centering\tabstyle\begin{tabular}{@{}lcclcccc@{}}
\toprule
 & \multicolumn{2}{c}{goal shift} &  & \multicolumn{2}{c}{success} & \multicolumn{2}{c}{gap to the expert (cm)} \\
\cmidrule(lr){2-3}\cmidrule(lr){5-6}\cmidrule(lr){7-8}
Family & cm & radii & Agent & training & held-out & training & held-out \\
\midrule
reach & 3.7 & 0.73 & Prompt-DT & 0.98\sd{0.04} & 0.60\sd{0.08} & \phantom{$-$}0.6\sd{0.3} & \phantom{0}$-$4.7\sd{0.1} \\
 &  &  & mini-DPT & \hsna & \hsna & $-$0.5\sd{0.5} & \phantom{0}$-$5.0\sd{0.9} \\
\addlinespace
reach-wall & 3.7 & 0.73 & Prompt-DT & \hsna & \hsna & \phantom{$-$}0.2\sd{1.1} & \phantom{0}$-$4.7\sd{0.5} \\
 &  &  & mini-DPT & \hsna & \hsna & $-$2.2\sd{0.5} & \phantom{0}$-$7.0\sd{0.5} \\
\addlinespace
push & 3.6 & 0.72 & Prompt-DT & 0.97\sd{0.04} & 0.55\sd{0.10} & \phantom{$-$}0.8\sd{0.3} & \phantom{0}$-$4.1\sd{0.8} \\
 &  &  & mini-DPT & 0.93\sd{0.04} & 0.63\sd{0.13} & \phantom{$-$}1.3\sd{0.5} & \phantom{0}$-$1.4\sd{0.7} \\
\addlinespace
soccer & 9.7 & 1.39 & Prompt-DT & 0.93\sd{0.06} & 0.22\sd{0.12} & $-$0.3\sd{1.2} & $-$15.5\sd{7.6} \\
 &  &  & mini-DPT & 0.88\sd{0.06} & 0.32\sd{0.11} & $-$1.2\sd{1.3} & \phantom{0}$-$8.8\sd{2.8} \\
\addlinespace
pick-place & 3.7 & 0.52 & Prompt-DT & 0.99\sd{0.02} & 0.63\sd{0.17} & $-$0.4\sd{0.3} & \phantom{0}$-$2.9\sd{2.7} \\
 &  &  & mini-DPT & 0.98\sd{0.02} & 0.73\sd{0.08} & \phantom{$-$}0.0\sd{0.1} & \phantom{0}$-$4.0\sd{0.7} \\
\addlinespace
plate-slide & 4.6 & 0.66 & Prompt-DT & 1.00\sd{0.00} & 0.72\sd{0.07} & $-$0.4\sd{0.7} & \phantom{0}$-$4.8\sd{0.6} \\
 &  &  & mini-DPT & 1.00\sd{0.00} & 0.87\sd{0.05} & \phantom{$-$}0.5\sd{0.2} & \phantom{0}$-$3.6\sd{0.4} \\
\bottomrule
\end{tabular}\par}
\end{table}

\paragraph{Input control and slope attribution.}
On HalfCheetah-Vel the input control of Prompt-DT has an in-hull slope of \napLzeroSlope{}, against \napProbeSlope{} for its rollout-state probe (Table~\ref{tab:apprtg}), and both slopes stay small beyond the hull (Table~\ref{tab:swap}, control column). %
The input therefore contains much of the parameter inside the hull, and neither the input nor the probe follows it beyond.
Three different quantities happen to equal \napInvSlope{}, namely the in-hull slopes of Prompt-DT's action inversion and achieved speed and the below-hull slope of the prompt check (Table~\ref{tab:appaudit}). %
The rollout-state probe is not one of them.

\subsection{Model size and training-task count}
\label{app:sweep}

Table~\ref{tab:appsweep} gives the band means behind the pooled gains of Table~\ref{tab:scale}, and Table~\ref{tab:appsweepseeds} gives the canonical-window gain of each seed for the three Prompt-DT sizes.
For Prompt-DT the achieved speed and action inversion stay near the hull edge on every band, at every size and task count.
The canonical-window gain of Prompt-DT-L, \napGainL{} with a seed standard deviation of \napGainLsd{}, lies just inside the partial range, and we report the rise with size by its spread without a test. %
On Ant-Dir, Prompt-DT-M stays inside the training sector as Prompt-DT does, with canonical-window near-band means of \napAntMBelow{} and \napAntMAbove{} rad against sector edges at $\pm$\napSectorEdge{} rad. %
The larger mini-DPT-M reads past both edges, at \napAntDptMBelow{} and \napAntDptMAbove{} rad, while its achieved heading stays inside the sector, with near-band gains of \napAntDptMGainBelow{} and \napAntDptMGainAbove{}. %
On MetaWorld push the probe of Prompt-DT-M fails its gate in every window, as that of Prompt-DT does, and its held-out success is \napPushMSucc{} against \napPushSSucc{} for Prompt-DT under the constant target. %

\begin{table}[!ht]
\caption{\textbf{Band means of every readout in the size and task-count sweep.} HalfCheetah-Vel, constant return-to-go target for Prompt-DT. Each cell is the estimated or achieved speed in m/s averaged over a held-out band, and the first row gives the mean target of the band. Six seeds, mean $\pm$ standard deviation.}
\label{tab:appsweep}
\par\vspace{3pt}{\centering\tabstyle\begin{tabular}{@{}llcccc@{}}
\toprule
 &  & \multicolumn{2}{c}{below the hull} & \multicolumn{2}{c}{above the hull} \\
\cmidrule(lr){3-4}\cmidrule(lr){5-6}
Model & Readout & near band & far band & near band & far band \\
\midrule
\multicolumn{2}{l}{mean target of the band} & 0.80\phantom{\sd{0000}} & 0.30\phantom{\sd{0000}} & 3.30\phantom{\sd{0000}} & 3.80\phantom{\sd{0000}} \\
\addlinespace
Prompt-DT (S) & probe, canonical window & 1.14\sd{0.03} & 1.09\sd{0.05} & 3.01\sd{0.03} & 3.15\sd{0.05} \\
 & probe, first step & 1.08\sd{0.06} & 1.08\sd{0.08} & 2.98\sd{0.05} & 3.10\sd{0.07} \\
 & achieved speed & 1.14\sd{0.03} & 1.16\sd{0.08} & 2.93\sd{0.02} & 2.98\sd{0.03} \\
 & action inversion & 1.12\sd{0.02} & 1.13\sd{0.06} & 2.92\sd{0.01} & 2.98\sd{0.02} \\
\addlinespace
Prompt-DT-M & probe, canonical window & 1.02\sd{0.02} & 0.88\sd{0.04} & 3.03\sd{0.01} & 3.17\sd{0.02} \\
\bottomrule
\end{tabular}\par}
\end{table}

\begin{table}[!ht]
\caption{\textbf{Canonical-window pooled gain of each seed} for the three Prompt-DT sizes on HalfCheetah-Vel, with the mean and standard deviation over the six seeds.}
\label{tab:appsweepseeds}
\par\vspace{3pt}{\centering\tabstyle\begin{tabular}{@{}lccccccc@{}}
\toprule
Model & seed 0 & seed 1 & seed 2 & seed 3 & seed 4 & seed 5 & mean \\
\midrule
Prompt-DT (S) & 0.03 & 0.11 & 0.08 & 0.04 & 0.06 & 0.03 & 0.06\sd{0.03} \\
Prompt-DT-M & 0.22 & 0.21 & 0.28 & 0.21 & 0.20 & 0.25 & 0.23\sd{0.03} \\
Prompt-DT-L & 0.43 & 0.23 & 0.57 & 0.41 & 0.34 & 0.23 & 0.37\sd{0.12} \\
\bottomrule
\end{tabular}
\par}
\end{table}

Tables~\ref{tab:appn10} and~\ref{tab:appn10beh} give the readouts on the ten held-in tasks of the 10-task variants, which lie between two training tasks inside the hull.
A held-in slope near one cannot separate interpolation from returning the nearest training task, because ten training speeds spread over the hull give such a slope either way.
Table~\ref{tab:appn10lookup} therefore measures $r$, the fraction of the distance from the nearest training value to the target that a readout recovers on each held-in task.
For Prompt-DT, $r$ is near zero in the canonical window and negative for behavior, so most held-in estimates lie nearer a training speed than their target, and mini-DPT recovers part of each gap.

\begin{table}[!ht]
\caption{\textbf{Held-in probe readouts of the ten-task variants.} Probe $R^2$ on the held-in tasks and slope of the estimate against the target there for each probe window, under the constant return-to-go target for Prompt-DT. A slope is shown only where the held-in $R^2$ reaches $0.70$ before rounding, which Prompt-DT on Ant-Dir does in no window. Six seeds, mean $\pm$ standard deviation.}
\label{tab:appn10}
\par\vspace{3pt}{\centering\tabstyle\begin{tabular}{@{}llcc@{}}
\toprule
Family, agent & Probe window & Held-in $R^2$ & Held-in slope \\
\midrule
HalfCheetah-Vel, Prompt-DT & acting, constant target & 0.79\sd{0.06} & 0.97\sd{0.04} \\
 & first step $t=0$ & 0.85\sd{0.06} & 0.81\sd{0.06} \\
 & first steps $t \in [0,4]$ & 0.85\sd{0.05} & 0.86\sd{0.06} \\
 & teacher-forced, full & 0.76\sd{0.13} & 0.76\sd{0.12} \\
 & teacher-forced, $t \in [0,4]$ & 0.88\sd{0.03} & 0.88\sd{0.06} \\
\addlinespace
HalfCheetah-Vel, mini-DPT & acting, constant target & 0.82\sd{0.08} & 0.76\sd{0.09} \\
 & first step $t=0$ & 0.93\sd{0.02} & 0.87\sd{0.02} \\
 & first steps $t \in [0,4]$ & 0.90\sd{0.06} & 0.83\sd{0.06} \\
 & teacher-forced, full & 0.91\sd{0.03} & 1.01\sd{0.02} \\
 & teacher-forced, $t \in [0,4]$ & 0.93\sd{0.04} & 1.02\sd{0.02} \\
\addlinespace
Ant-Dir, Prompt-DT & acting, constant target & 0.67\sd{0.07} & \hsna \\
 & first step $t=0$ & 0.70\sd{0.07} & \hsna \\
 & first steps $t \in [0,4]$ & 0.69\sd{0.07} & \hsna \\
 & teacher-forced, full & 0.63\sd{0.08} & \hsna \\
 & teacher-forced, $t \in [0,4]$ & 0.62\sd{0.08} & \hsna \\
\bottomrule
\end{tabular}\par}
\end{table}

\begin{table}[!ht]
\caption{\textbf{Held-in behavior and return of the ten-task variants.} Held-in slopes of the achieved speed or heading and of action inversion, and the band-mean return on training, held-in and held-out tasks, under the constant return-to-go target for Prompt-DT. Six seeds, mean $\pm$ standard deviation.}
\label{tab:appn10beh}
\par\vspace{3pt}{\centering\tabstylesmall\begin{tabular}{@{}llcccccc@{}}
\toprule
 &  & \multicolumn{2}{c}{held-in slope} & \multicolumn{4}{c}{return} \\
\cmidrule(lr){3-4}\cmidrule(lr){5-8}
Family & Agent & speed or heading & inversion & training & held-in & near band & far band \\
\midrule
HalfCheetah-Vel & Prompt-DT & 0.96\sd{0.04} & 0.97\sd{0.04} & \phantom{0}$-$27\sd{1\phantom{0}} & \phantom{0}$-$58\sd{4\phantom{0}} & \phantom{0}$-$97\sd{4\phantom{0}} & $-$186\sd{2\phantom{0}} \\
 & mini-DPT & 1.08\sd{0.03} & 1.09\sd{0.03} & \phantom{0}$-$26\sd{1\phantom{0}} & \phantom{0}$-$36\sd{3\phantom{0}} & \phantom{0}$-$71\sd{5\phantom{0}} & $-$139\sd{3\phantom{0}} \\
\addlinespace
Ant-Dir & Prompt-DT & 0.83\sd{0.06} & 0.85\sd{0.04} & \phantom{$-$}836\sd{24} & \phantom{$-$}789\sd{25} & \phantom{$-$}595\sd{40} & \phantom{0}\phantom{$-$}56\sd{39} \\
\bottomrule
\end{tabular}\par}
\end{table}

\begin{table}[!ht]
\caption{\textbf{Held-in estimates of the ten-task variants lie near a training task.} The first column is the fraction of held-in tasks whose estimate lies nearer a training value than the target. The quantity $r$ is the fraction of the distance from the nearest training value to the target that the readout recovers, $0$ for the nearest training task and $1$ for the target, and the last column applies it to the training tasks as a calibration. Six seeds, mean $\pm$ standard deviation.}
\label{tab:appn10lookup}
\par\vspace{3pt}{\centering\tabstyle\begin{tabular}{@{}llccc@{}}
\toprule
Family, agent & Readout & \hdtwo{Nearer a}{training value} & \hdtwo{$r$,}{held-in} & \hdtwo{$r$,}{training} \\
\midrule
HalfCheetah-Vel, Prompt-DT & teacher-forced, $t \in [0,4]$ & 0.63\sd{0.05} & $-$0.01\sd{0.17} & 1.00\sd{0.02} \\
 & first step, $t = 0$ & 0.72\sd{0.07} & $-$0.09\sd{0.34} & 0.99\sd{0.02} \\
 & action inversion & 0.82\sd{0.04} & $-$0.61\sd{0.17} & 1.02\sd{0.03} \\
 & achieved speed & 0.90\sd{0.08} & $-$0.69\sd{0.22} & 1.00\sd{0.07} \\
\addlinespace
HalfCheetah-Vel, mini-DPT & teacher-forced, $t \in [0,4]$ & 0.53\sd{0.07} & \phantom{$-$}0.40\sd{0.22} & 0.99\sd{0.02} \\
 & first step, $t = 0$ & 0.75\sd{0.08} & \phantom{$-$}0.35\sd{0.19} & 1.00\sd{0.00} \\
 & action inversion & 0.52\sd{0.11} & \phantom{$-$}0.26\sd{0.10} & 0.99\sd{0.03} \\
 & achieved speed & 0.52\sd{0.07} & \phantom{$-$}0.30\sd{0.11} & 0.98\sd{0.03} \\
\addlinespace
Ant-Dir, Prompt-DT & teacher-forced, $t \in [0,4]$ & 0.73\sd{0.16} & $-$0.27\sd{0.14} & 0.99\sd{0.01} \\
 & first step, $t = 0$ & 0.75\sd{0.13} & $-$0.26\sd{0.15} & 0.99\sd{0.01} \\
 & action inversion & 0.78\sd{0.09} & $-$0.04\sd{0.32} & 1.12\sd{0.06} \\
 & achieved heading & 0.88\sd{0.13} & $-$0.20\sd{0.42} & 0.89\sd{0.09} \\
\bottomrule
\end{tabular}\par}
\end{table}

\subsection{Return-to-go target and prompt-removed controls}
\label{app:rtgcontrols}

Table~\ref{tab:apprtg} compares the per-task target of the main rollouts with the constant target for every acting readout of Prompt-DT on HalfCheetah-Vel and on the Ant-Dir near band, and Table~\ref{tab:apprtgtf} compares the two targets of the teacher-forced probe.
No pooled gain crosses a cutoff when the target changes. %
Table~\ref{tab:appnoprompt} gives the acting prompt-removed control of the larger and task-count variants, which still recovers part of the parameter through the falling return-to-go token.

\begin{table}[!ht]
\caption{\textbf{The return-to-go target does not change the acting readouts.} Prompt-DT under the per-task target of the main rollouts, which is each task's expert return, and under the constant target, which is the training-mean expert return. The Ant-Dir rows are the near band. Six seeds, mean $\pm$ standard deviation. The HalfCheetah-Vel slope inside the hull keeps three decimals, because the text compares it across readouts.}
\label{tab:apprtg}
\par\vspace{3pt}{\centering\tabstylesmall\begin{tabular}{@{}lllccc@{}}
\toprule
Family & Quantity & Target & \hdtwo{Rollout-state}{probe} & \hdtwo{Achieved speed}{or heading} & \hdtwo{Action}{inversion} \\
\midrule
HalfCheetah-Vel & slope inside the hull & per-task & \rlap{\phantom{$-$}0.981\sd{0.007}}\phantom{$-$0.01\sd{0.05}} & \rlap{\phantom{$-$}1.008\sd{0.010}}\phantom{$-$0.01\sd{0.07}} & \rlap{\phantom{$-$}1.008\sd{0.004}}\phantom{\phantom{$-$}0.00\sd{0.07}} \\
 &  & constant & \rlap{\phantom{$-$}0.985\sd{0.003}}\phantom{$-$0.01\sd{0.05}} & \rlap{\phantom{$-$}1.007\sd{0.012}}\phantom{$-$0.01\sd{0.07}} & \rlap{\phantom{$-$}1.004\sd{0.005}}\phantom{\phantom{$-$}0.00\sd{0.07}} \\
 & slope below the hull & per-task & $-$0.01\sd{0.05} & $-$0.01\sd{0.07} & \phantom{$-$}0.00\sd{0.07} \\
 &  & constant & $-$0.04\sd{0.06} & $-$0.03\sd{0.08} & $-$0.02\sd{0.08} \\
 & slope above the hull & per-task & \phantom{$-$}0.15\sd{0.04} & \phantom{$-$}0.12\sd{0.02} & \phantom{$-$}0.15\sd{0.03} \\
 &  & constant & \phantom{$-$}0.13\sd{0.05} & \phantom{$-$}0.12\sd{0.02} & \phantom{$-$}0.14\sd{0.03} \\
 & mean, near band below & per-task & \phantom{$-$}1.16\sd{0.02} & \phantom{$-$}1.15\sd{0.04} & \phantom{$-$}1.12\sd{0.02} \\
\bottomrule
\end{tabular}\par}
\end{table}

\begin{table}[!ht]
\caption{\textbf{The teacher-forced probe under two return-to-go targets.} HalfCheetah-Vel, Prompt-DT, canonical window, under the expert return of the reference task, which the replay uses, and under each task's own expert return. Six seeds, mean $\pm$ standard deviation. The slope inside the hull keeps three decimals as in Table~\ref{tab:apprtg}.}
\label{tab:apprtgtf}
\par\vspace{3pt}{\centering\tabstyle\begin{tabular}{@{}lcc@{}}
\toprule
Quantity & Reference target & Per-task target \\
\midrule
slope inside the hull & \rlap{\phantom{$-$}0.964\sd{0.006}}\phantom{\phantom{$-$}0.00\sd{0.07}} & \rlap{\phantom{$-$}0.963\sd{0.007}}\phantom{\phantom{$-$}0.01\sd{0.07}} \\
slope below the hull & \phantom{$-$}0.00\sd{0.07} & \phantom{$-$}0.01\sd{0.07} \\
slope above the hull & \phantom{$-$}0.29\sd{0.04} & \phantom{$-$}0.31\sd{0.06} \\
mean, near band below & \phantom{$-$}1.22\sd{0.09} & \phantom{$-$}1.22\sd{0.09} \\
mean, far band below & \phantom{$-$}1.23\sd{0.12} & \phantom{$-$}1.23\sd{0.13} \\
mean, near band above & \phantom{$-$}3.03\sd{0.03} & \phantom{$-$}3.03\sd{0.03} \\
mean, far band above & \phantom{$-$}3.16\sd{0.04} & \phantom{$-$}3.17\sd{0.06} \\
gain, near band below & $-$0.41\sd{0.30} & $-$0.40\sd{0.31} \\
gain, far band below & $-$0.17\sd{0.15} & $-$0.16\sd{0.16} \\
gain, near band above & \phantom{$-$}0.09\sd{0.09} & \phantom{$-$}0.11\sd{0.11} \\
gain, far band above & \phantom{$-$}0.20\sd{0.05} & \phantom{$-$}0.21\sd{0.07} \\
pooled gain & $-$0.03\sd{0.10} & $-$0.02\sd{0.11} \\
\bottomrule
\end{tabular}\par}
\end{table}

\begin{table}[!ht]
\caption{\textbf{Removing the prompt leaves the return token as the only source of task information.} Cross-validated $R^2$ of the acting probe with the prompt removed, under the constant return-to-go target. Under teacher forcing the same control contains no task information. Six seeds, mean $\pm$ standard deviation.}
\label{tab:appnoprompt}
\par\vspace{3pt}{\centering\tabstyle\begin{tabular}{@{}llc@{}}
\toprule
Family & Model & Probe $R^2$ without the prompt \\
\midrule
HalfCheetah-Vel & Prompt-DT-M & 0.67\sd{0.14} \\
 & Prompt-DT-L & 0.66\sd{0.06} \\
 & Prompt-DT, 39-task & 0.29\sd{0.11} \\
 & Prompt-DT, 10-task & 0.47\sd{0.17} \\
\addlinespace
Ant-Dir & Prompt-DT-M & 0.16\sd{0.03} \\
 & Prompt-DT, 10-task & 0.06\sd{0.04} \\
\addlinespace
MetaWorld push & Prompt-DT-M & 0.29\sd{0.01} \\
\bottomrule
\end{tabular}\par}
\end{table}

\subsection{Classical context encoders on eight families}
\label{app:classical8}

Table~\ref{tab:appclassical8} applies the same probe to frozen CSRO, UNICORN and ER-TRL checkpoints on HalfCheetah-Vel, Ant-Dir, Ant-Goal, Humanoid-Dir and the four mass and friction families, with the protocol of Appendix~\ref{app:arms}. %
The seeds are the checkpoints available for each cell. The Ant-Goal rows use the corrected left-arc near band, and the circular rows give near-band gains.
On every cell whose probe passes, the code follows the parameter inside the hull and every out-of-hull gain is negative, so the code ends, on average, inside the hull edge.
Walker-Friction fails the gate for all three encoders, and ER-TRL also fails it on Ant-Goal and comes near it on Walker-Mass.

\begin{table}[!ht]
\caption{\textbf{Classical context encoders keep their task code inside the hull on all eight families.} Frozen CSRO, UNICORN and ER-TRL checkpoints read with the same ridge probe, with the leave-one-task-out $R^2$ on training tasks and a gate of $0.70$. The slope is that of the probed code against the parameter inside the hull. The gain is pooled beyond the hull, and for the two circular families, marked $\circ$, it is the gain on the near band on either side of the training sector. Mean $\pm$ standard deviation over the seeds listed. Bold marks a probe that passes the gate, a superscript $\sim$ marks a near-gate value, $0.60 \leq R^2 < 0.70$, and a cell whose probe misses the gate shows no slope or gain.}
\label{tab:appclassical8}
\par\vspace{3pt}{\centering\tabstyle\begin{tabular}{@{}llcccc@{}}
\toprule
Family & Encoder & Seeds & Probe $R^2$ & \hdtwo{Slope}{inside the hull} & \hdtwo{Gain}{beyond the hull} \\
\midrule
HalfCheetah-Vel & CSRO & 5 & \textbf{0.95}\sd{0.02} & 0.95\sd{0.05} & $-$0.15\sd{0.11} \\
 & UNICORN & 5 & \textbf{1.00}\sd{0.00} & 1.00\sd{0.00} & $-$0.05\sd{0.05} \\
 & ER-TRL & 5 & \textbf{0.95}\sd{0.02} & 0.97\sd{0.01} & $-$0.16\sd{0.07} \\
\addlinespace
Ant-Dir & CSRO & 3 & \textbf{0.95}\sd{0.01} & 0.92\sd{0.02} & $-$0.27\sd{0.12}\rlap{$^{\circ}$} \\
 & UNICORN & 4 & \textbf{0.95}\sd{0.03} & 0.95\sd{0.02} & $-$0.08\sd{0.04}\rlap{$^{\circ}$} \\
 & ER-TRL & 3 & \textbf{0.92}\sd{0.02} & 0.95\sd{0.00} & $-$0.06\sd{0.01}\rlap{$^{\circ}$} \\
\addlinespace
Ant-Goal & CSRO & 4 & \textbf{0.89}\sd{0.03} & 0.93\sd{0.03} & $-$0.36\sd{0.07} \\
\bottomrule
\end{tabular}\par}
\end{table}

\subsection{The intervention in full}
\label{app:manipmw}

Table~\ref{tab:appmwswap} gives the MetaWorld success rates and gaps behind the two sentences the main text spends on manipulation.
One control row, for the reach family with an obstacle, comes from a rerun with success logging.
On Ant-Dir the near-band probe mean above the sector moves from \napAntCtlMean{} rad for the control, inside the edge at \napSectorEdge{} rad, to \napAntStatsMean{} rad for statsC, outside it, against a true band mean of \napAntTrue{} rad. %
The variant statsC lowers the training-task inversion accuracy on HalfCheetah-Vel from \napInvCtl{} to \napInvStatsC{}, below the gate, so its inversion slopes are never read alone. %
The intervention does not improve performance in general. On the HalfCheetah-Vel far bands statsC returns \napRetStatsCFar{} against \napRetCtlFar{} for the control. %
The completed Humanoid-Dir run fails the corrected screen of Appendix~\ref{app:stats} and the readout gates, so it supports no conclusion.

\begin{table}[!ht]
\caption{\textbf{The intervention on MetaWorld, family by family.} Success on training tasks and on the held-out band, and the expert-relative gap on the held-out band. Bold marks the higher success rate and the smaller absolute gap of each pair. Six seeds, mean $\pm$ standard deviation.}
\label{tab:appmwswap}
\par\vspace{3pt}{\centering\tabstyle\begin{tabular}{@{}lcccccc@{}}
\toprule
 & \multicolumn{2}{c}{training success} & \multicolumn{2}{c}{held-out success} & \multicolumn{2}{c}{held-out gap (cm)} \\
\cmidrule(lr){2-3}\cmidrule(lr){4-5}\cmidrule(lr){6-7}
Family & control & statsC & control & statsC & control & statsC \\
\midrule
reach & \textbf{0.98}\sd{0.04} & 0.97\sd{0.04} & 0.60\sd{0.08} & \textbf{0.88}\sd{0.07} & \phantom{0}$-$4.7\sd{0.1} & $-$\textbf{3.5}\sd{0.6} \\
reach-wall & \textbf{0.84}\sd{0.08} & 0.78\sd{0.14} & 0.65\sd{0.05} & \textbf{0.73}\sd{0.17} & \phantom{0}$-$4.7\sd{0.5} & $-$\textbf{3.6}\sd{0.9} \\
pick-place & \textbf{0.99}\sd{0.02} & 0.92\sd{0.05} & 0.63\sd{0.17} & \textbf{0.77}\sd{0.12} & \phantom{0}$-$2.9\sd{2.7} & \phantom{$-$}\textbf{0.4}\sd{3.9} \\
soccer & \textbf{0.93}\sd{0.06} & 0.73\sd{0.11} & 0.22\sd{0.12} & \textbf{0.32}\sd{0.13} & $-$15.5\sd{7.6} & $-$\textbf{9.6}\sd{3.6} \\
plate-slide & \textbf{1.00}\sd{0.00} & \textbf{1.00}\sd{0.00} & 0.72\sd{0.07} & \textbf{1.00}\sd{0.00} & \phantom{0}$-$4.8\sd{0.6} & $-$\textbf{3.4}\sd{1.3} \\
\bottomrule
\end{tabular}\par}
\end{table}

\section{Supporting experiments}
\label{app:supporting}

\subsection{The oracle code}
\label{app:oracle}

The oracle experiment separates a failure to infer the task from a failure to execute it. It runs on HalfCheetah-Vel with the six statsC checkpoints, forty tasks and five episodes per task.
The variant statsC computes its code as $z = W\phi + b$ from the mean prompt speed $\phi$, so replacing $\phi$ by the target $\theta$ gives the oracle code exactly, as in task-vector interventions \citep{hendel2023taskvectors}. %
The measured code uses the prompt's own statistic, and the boundary code uses the nearest target inside the training range.
The measured and oracle codes earn the same return in every band within seed variation (Table~\ref{tab:apporacle}), so the comparison that matters is oracle against boundary.
Below the hull the oracle code recovers \napOracleClosed{} percent of the return gap between the boundary code and the expert (Table~\ref{tab:appdecomp}). %
Above the hull it does worse than the boundary code. On the far band the policy runs at \napOracleFarV{} m/s with the oracle code and at \napBoundFarV{} m/s with the boundary code, while the expert earns \napExpertFar{} there. %
With the oracle code the agent neither overshoots nor falls (Table~\ref{tab:appbehav}). It lowers its body and nearly stops, so the low return is a speed error sustained over the episode and not an artifact of the reward.
The filmB variant has no exact oracle, because its code comes from a learned recurrent encoder, so we report none for it.

\begin{table}[!ht]
\caption{\textbf{Band-mean return on HalfCheetah-Vel under the measured, oracle and boundary codes.} Bold marks the best of the three codes in each band, and the expert column is the reference. Six seeds, mean $\pm$ standard deviation.}
\label{tab:apporacle}
\par\vspace{3pt}{\centering\tabstyle\begin{tabular}{@{}lcccc@{}}
\toprule
Band ($\theta$) & Expert & Measured code & Oracle code & Boundary code \\
\midrule
training $[1.1, 3.0]$ & $-$22.06 & \phantom{0}$-$26.05\sd{0.27\phantom{00}} & \phantom{0}$-$\textbf{26.03}\sd{0.37\phantom{00}} & \phantom{0}$-$\textbf{26.03}\sd{0.37} \\
near band below $[0.6, 1.0]$ & \phantom{0}$-$4.79 & \phantom{0}$-$34.01\sd{8.00\phantom{00}} & \phantom{0}$-$\textbf{33.41}\sd{7.72\phantom{00}} & \phantom{0}$-$66.33\sd{2.12} \\
far band below $[0.1, 0.5]$ & \phantom{0}$-$1.87 & \phantom{0}$-$\textbf{58.63}\sd{9.37\phantom{00}} & \phantom{0}$-$59.37\sd{9.20\phantom{00}} & $-$162.61\sd{2.26} \\
near band above $[3.1, 3.5]$ & $-$46.52 & $-$130.76\sd{14.54\phantom{0}} & $-$129.26\sd{13.78\phantom{0}} & $-$\textbf{100.43}\sd{2.84} \\
far band above $[3.6, 4.0]$ & $-$61.97 & $-$630.90\sd{116.42} & $-$628.14\sd{121.27} & $-$\textbf{200.48}\sd{3.78} \\
\bottomrule
\end{tabular}\par}
\end{table}

\begin{table}[!ht]
\caption{\textbf{Decomposition of the return gap on HalfCheetah-Vel.} The total gap is that between the boundary code and the expert. Bold marks the larger of the two terms in each row, which is the binding constraint there. The two sides of the hull are never added. Six seeds, mean $\pm$ standard deviation.}
\label{tab:appdecomp}
\par\vspace{3pt}{\centering\tabstyle\begin{tabular}{@{}lcccc@{}}
\toprule
Band & Total gap & \hdtwo{Closed by}{the oracle code} & \hdtwo{Remaining gap}{to the expert} & \hdtwo{Share closed by}{the oracle code} \\
\midrule
near band below & \phantom{0}61.53\sd{2.12} & \phantom{0}\phantom{$-$}\textbf{32.92}\sd{8.05\phantom{00}} & \phantom{0}28.61\sd{7.72\phantom{00}} & \phantom{0}\phantom{$-$}53.4\%\sd{12.8} \\
far band below & 160.75\sd{2.26} & \phantom{$-$}\textbf{103.24}\sd{10.62\phantom{0}} & \phantom{0}57.50\sd{9.20\phantom{00}} & \phantom{0}\phantom{$-$}64.2\%\sd{6.0\phantom{0}} \\
all below $[0.1, 1.0]$ & 111.14\sd{2.18} & \phantom{0}\phantom{$-$}\textbf{68.08}\sd{8.67\phantom{00}} & \phantom{0}43.06\sd{7.70\phantom{00}} & \phantom{0}\phantom{$-$}61.2\%\sd{7.2\phantom{0}} \\
near band above & \phantom{0}53.91\sd{2.84} & \phantom{0}$-$28.83\sd{14.81\phantom{0}} & \phantom{0}\textbf{82.74}\sd{13.78\phantom{0}} & \phantom{0}$-$54.3\%\phantom{\sd{0000}} \\
far band above & 138.51\sd{3.78} & $-$427.66\sd{120.12} & \textbf{566.17}\sd{121.27} & $-$308.3\%\phantom{\sd{0000}} \\
all above $[3.1, 4.0]$ & \phantom{0}96.21\sd{3.18} & $-$228.24\sd{64.18\phantom{0}} & \textbf{324.46}\sd{64.58\phantom{0}} & $-$237.3\%\phantom{\sd{0000}} \\
\bottomrule
\end{tabular}\par}
\end{table}

\begin{table}[!ht]
\caption{\textbf{Steady-state behavior on HalfCheetah-Vel}, $t \geq 100$, band means over six seeds, with the speed $v$ in m/s. Bold marks the better reward per step on the far band above the hull, where the oracle and boundary codes are compared.}
\label{tab:appbehav}
\par\vspace{3pt}{\centering\tabstyle\begin{tabular}{@{}llccccccc@{}}
\toprule
Code & Band (m/s) & $v$ & $v - \theta$ & $v -$ edge & \hdtwo{Torso}{height} & \hdtwo{Largest}{$|$pitch$|$} & \hdtwo{Reward}{per step} & Residual \\
\midrule
oracle & inside the hull & 2.04 & $-$0.01 & $-$0.01 & $-$0.12 & 0.23 & $-$0.06 & $-$0.01 \\
 & below, $[0.1, 1.0]$ & 0.50 & $-$0.05 & $-$0.60 & $-$0.11 & 0.33 & $-$0.23 & $-$0.04 \\
 & above, $[3.1, 3.5]$ & 2.96 & $-$0.34 & $-$0.04 & $-$0.12 & 0.20 & $-$0.42 & $-$0.06 \\
 & above, $[3.6, 4.0]$ & 0.80 & $-$3.00 & $-$2.20 & $-$0.19 & 0.09 & $-$3.05 & $-$0.05 \\
\addlinespace
boundary & above, $[3.6, 4.0]$ & 2.99 & $-$0.81 & $-$0.01 & $-$0.11 & 0.15 & $-$\textbf{0.86} & $-$0.05 \\
\bottomrule
\end{tabular}\par}
\end{table}

\subsection{Widening the training range}
\label{app:widening}

The control is Prompt-DT trained on the twenty original tasks, and the widened variant adds ten exactly relabeled tasks up to $3.5$ m/s (Appendix~\ref{app:families}), three seeds each with identical hyperparameters.
The reward $-|v_t - \theta| - 0.05\|a_t\|^2$ recovers $v_t$ from a stored transition, and replaying the recovered speeds reproduces the stored rewards to numerical precision.
On the near band, now inside its training range, the widened variant reaches \napWideNearSpeed{} m/s against a true band mean of $3.3$ m/s, so it learned the added tasks. %
On the far band, which no relabeling touched, every readout moves its stopping point from the old edge to just inside the new one, and keeps only a small fraction of its in-range slope (Table~\ref{tab:appwidefar}).
This is consistent with a boundary that follows coverage over the one range we could relabel exactly, and it does not establish such a boundary elsewhere.

\begin{table}[!ht]
\caption{\textbf{The far band after widening}, $\theta \in [3.6, 4.0]$ m/s, the only band the relabeling never touched. The value is the band mean of each readout in m/s, and the slope is that of the readout against the target within the band. The last column divides the far-band slope of the widened variant by its slope inside the hull. Bold marks the variant whose value lies further beyond the old edge of $3.0$ m/s. The last row gives the return, and the expert return on this band is \napExpertFar{}. Three seeds per variant, mean $\pm$ standard deviation.}
\label{tab:appwidefar}
\par\vspace{3pt}{\centering\tabstyle\begin{tabular}{@{}lccccc@{}}
\toprule
 & \multicolumn{2}{c}{control} & \multicolumn{2}{c}{widened} &  \\
\cmidrule(lr){2-3}\cmidrule(lr){4-5}
Readout & value & slope & value & slope & \hdtwo{Far slope over}{slope inside} \\
\midrule
achieved speed & 2.98\sd{0.01} & $-$0.16\sd{0.03} & \textbf{3.33}\sd{0.01} & 0.14\sd{0.05} & 0.14 \\
action inversion & 2.98\sd{0.01} & $-$0.05\sd{0.02} & \textbf{3.32}\sd{0.02} & 0.25\sd{0.05} & 0.25 \\
action inversion, hard estimate & 2.96\sd{0.01} & \phantom{$-$}0.01\sd{0.01} & \textbf{3.31}\sd{0.03} & 0.24\sd{0.06} & \hsna \\
rollout-state probe & 2.96\sd{0.01} & $-$0.22\sd{0.06} & \textbf{3.30}\sd{0.11} & 0.17\sd{0.15} & 0.17 \\
\quad input control & 2.88\sd{0.01} & $-$0.12\sd{0.02} & 3.14\sd{0.02} & 0.12\sd{0.06} & \hsna \\
\addlinespace
return & $-$200\sd{1} & $-$225\sd{5} & $-$\textbf{141}\sd{3} & $-$173\sd{6} & \hsna \\
\bottomrule
\end{tabular}\par}
\end{table}

\subsection{The prompt check}
\label{app:promptcheck}

If the out-of-hull target were absent from the context, no readout could recover it.
The prompt check regresses the mean achieved speed over the context transitions on the target, with no model involved (Table~\ref{tab:appaudit}).
For the trajectory prompt of Prompt-DT the slope is near one below, inside and above the hull, so the prompt carries the target beyond the hull.
The other rows are contexts of independent transitions drawn from the task's offline data, of the size mini-DPT uses and of the prompt size, and they also follow the target.
Lack of target information in this statistic therefore does not explain why the estimate stops at the edge.

\begin{table}[!ht]
\caption{\textbf{Prompt check of the context on HalfCheetah-Vel.} Each entry is the slope of the mean achieved speed over the context transitions against the target, with no model involved. Bold marks the context whose readout follows the target best in each region. Three decimals are kept, because Appendix~\ref{app:fullresults} names one of these slopes.}
\label{tab:appaudit}
\par\vspace{3pt}{\centering\tabstyle\begin{tabular}{@{}lccc@{}}
\toprule
Context & Below the hull & Inside the hull & Above the hull \\
\midrule
mini-DPT context, $H = 100$ & 0.987 & 0.953 & 0.882 \\
prompt i.i.d., $P = 100$ & 0.987 & 0.953 & 0.882 \\
prompt i.i.d., $P = 5$ & 0.888 & 0.797 & 0.816 \\
prompt trajectory, $P = 5$ & \textbf{1.008} & \textbf{1.007} & \textbf{1.043} \\
\bottomrule
\end{tabular}
\par}
\end{table}

\subsection{Meta-DT}
\label{app:metadt}

Meta-DT fails the eligibility test, so it was made a case study before any of its out-of-hull numbers were read, and it never enters a comparison.
Its normalized training-task return at the end of training is \napMetaFinal{} over three seeds, \napMetaBest{} at its best evaluation round, and no training task reaches $0.80$ on any seed. %
Its achieved speed responds weakly beyond the hull, as Prompt-DT's does, with an above-hull slope of \napMetaSpeedAbove{} against \napMetaSpeedIn{} inside. %

\subsection{Negative control for the intervention}
\label{app:negctrl}

The screen of Appendix~\ref{app:stats} uses the held-out bands, so the choice of families could have favored the intervention.
The negative control trains statsC on the five excluded families that had no statsC run, Hopper-Mass, Hopper-Friction, Walker-Mass, Walker-Friction and push. %
Each statistic is the one the training-only search had chosen before the screen excluded the family.
statsC uses the hyperparameters of Table~\ref{tab:apphyper}, six seeds per family, and is read with the control under the constant return-to-go target.
The teacher-forced replay was not run here, so the fixed-state window is the first five acting steps, and the gate is applied to the full-episode acting probe. %
Before the results we predicted that statsC would fail the eligibility test or the probe gate, or else show an out-of-hull pooled gain not separated from the control's, with a Welch $|t|$ below $2$. %
The prediction holds in all five families (Tables~\ref{tab:appnegctrl} and~\ref{tab:appnegctrlgain}). The probe gate fails in every family and seed, and every out-of-hull estimate stays inside the hull. %
On Hopper-Friction and Walker-Mass the statsC estimate lies less far inside than the control's, but it stays inside the hull with a failed gate. %

\begin{table}[!ht]
\caption{\textbf{On the excluded families, the statistic of statsC does not identify the task parameter, as predicted.} statsC on the families that the training-only pre-check excluded, read on acting rollouts under the constant return-to-go target, with Prompt-DT as the control. The probe $R^2$ is given over the full episode and over the first five steps, and bold marks a value that passes the gate. Six seeds, mean $\pm$ standard deviation.}
\label{tab:appnegctrl}
\par\vspace{3pt}{\centering\tabstyle\begin{tabular}{@{}llccccc@{}}
\toprule
 &  &  &  & \multicolumn{2}{c}{probe $R^2$, acting} &  \\
\cmidrule(lr){5-6}
Family & Variant & \hdtwo{Attainment on}{training tasks} & \hdtwo{Seeds}{$\geq 0.80$} & full episode & $t \leq 4$ & \hdtwo{Slope}{inside the hull} \\
\midrule
Hopper-Mass & control & 0.90\sd{0.04} & $6/6$ & \phantom{$-$}0.14 & \phantom{$-$}0.12 & 0.74\sd{0.04} \\
 & statsC & 0.96\sd{0.01} & $6/6$ & \phantom{$-$}0.25 & \phantom{$-$}0.33 & 0.48\sd{0.01} \\
\addlinespace
Hopper-Friction & control & 0.93\sd{0.03} & $6/6$ & \phantom{$-$}0.20 & $-$0.02 & 0.74\sd{0.02} \\
 & statsC & 0.93\sd{0.03} & $6/6$ & \phantom{$-$}0.18 & \phantom{$-$}0.03 & 0.50\sd{0.04} \\
\addlinespace
Walker-Mass & control & 0.89\sd{0.03} & $6/6$ & \phantom{$-$}0.37 & \phantom{$-$}0.60 & 0.87\sd{0.02} \\
 & statsC & 0.81\sd{0.14} & $3/6$ & \phantom{$-$}0.45 & \phantom{$-$}\textbf{0.72} & 0.65\sd{0.05} \\
\addlinespace
Walker-Friction & control & 0.85\sd{0.03} & $5/6$ & $-$0.04 & \phantom{$-$}0.10 & 0.77\sd{0.01} \\
 & statsC & 0.92\sd{0.04} & $6/6$ & $-$0.09 & $-$0.02 & 0.25\sd{0.06} \\
\addlinespace
MetaWorld push & control & 0.87\sd{0.06} & $5/6$ & $-$0.05 & $-$0.72 & 0.73\sd{0.06} \\
 & statsC & 0.86\sd{0.08} & $3/6$ & \phantom{$-$}0.14 & \phantom{$-$}0.48 & 0.40\sd{0.07} \\
\bottomrule
\end{tabular}\par}
\end{table}

\begin{table}[!ht]
\caption{\textbf{Gains beyond the hull in the negative control.} Pooled gain of the acting probe and of action inversion for the control and for statsC, with the Welch $t$ statistic of the difference in probe gain. Six seeds, mean $\pm$ standard deviation.}
\label{tab:appnegctrlgain}
\par\vspace{3pt}{\centering\tabstyle\begin{tabular}{@{}lccccc@{}}
\toprule
 & \multicolumn{3}{c}{probe gain beyond the hull} & \multicolumn{2}{c}{inversion gain beyond the hull} \\
\cmidrule(lr){2-4}\cmidrule(lr){5-6}
Family & control & statsC & Welch $t$ & control & statsC \\
\midrule
Hopper-Mass & $-$0.55\sd{0.13} & $-$0.95\sd{0.06} & $-$6.0 & $-$1.68\sd{0.01} & $-$1.73\sd{0.01} \\
Hopper-Friction & $-$1.67\sd{0.13} & $-$1.48\sd{0.10} & \phantom{$-$}2.6 & $-$1.61\sd{0.02} & $-$1.68\sd{0.01} \\
Walker-Mass & $-$0.93\sd{0.06} & $-$0.72\sd{0.07} & \phantom{$-$}5.3 & $-$1.52\sd{0.05} & $-$1.62\sd{0.06} \\
Walker-Friction & $-$1.67\sd{0.05} & $-$1.78\sd{0.05} & $-$3.8 & $-$1.69\sd{0.01} & $-$1.72\sd{0.00} \\
MetaWorld push & $-$0.53\sd{0.14} & $-$0.69\sd{0.09} & $-$2.0 & \phantom{$-$}0.76\sd{0.10} & \phantom{$-$}0.74\sd{0.12} \\
\bottomrule
\end{tabular}
\tabnote{Held-out success on MetaWorld push is $0.57 \pm 0.09$ for the control and $0.58 \pm 0.15$ for statsC.}\par}
\end{table}

\subsection{The constants of \texorpdfstring{Theorem~\ref{thm:confinement-main}}{Theorem 1}, measured}
\label{app:thm1const}

Theorem~\ref{thm:confinement-main} has three constants, the return sharpness $c$ of Assumption~\ref{ass:sharp}, the outward slack $\delta_{\mathrm{out}}$ and the proportional slack $\rho = \delta_{\mathrm{out}}/d$.
Measuring $c$ needs a policy whose estimate can be set to any value. Prompt-DT's cannot, so we measure $c$ on statsC, whose code can be set exactly, while $\delta_{\mathrm{out}}$ and $\rho$ are Prompt-DT's own. %
Each statsC checkpoint is run with the code of every target on the task grid on each of the forty tasks, five episodes per pair, with environment seeds shared across codes so that each loss is a paired difference. %
The sharpness uses codes in $H_{\bar\delta} = [0.9, 3.2]$ m/s, because the surrogate does not run faster than about \napSpeedCap{} m/s whatever its code. %
Since Assumption~\ref{ass:sharp} is a lower bound, we report conservative estimates over training tasks, separately for codes slower and faster than the task (Table~\ref{tab:appthm1}).
The conservative estimate is \napCLow{} to \napCHigh{} return per m/s, and Prompt-DT's slack is at most \napDeltaMax{} m/s, so $\rho$ is at most \napRhoMax{}, well below one (Table~\ref{tab:appthm1slack}). %
Pairing each seed's $c$ with its slack, the bound lies below the measured loss of Prompt-DT in every band, at \napFloorRatioLow{} to \napFloorRatioHigh{} of it (Table~\ref{tab:appthm1bound}). %
The bound is loose because the sharpness that Prompt-DT itself implies, \napCImpLow{} to \napCImpHigh{}, exceeds the surrogate's conservative estimate. %
The expert return stands in for $J^{\star}$, the slack is a band mean rather than a supremum, and the sweep uses the per-task return-to-go target. The table converts the sample standard deviations of the sweep script to the population convention. %

\begin{table}[!ht]
\caption{\textbf{The return sharpness $c$ of Theorem~\ref{thm:confinement-main}, measured on HalfCheetah-Vel} in return per m/s. The code of statsC is set to every target on the task grid, and each column is a conservative estimate over training tasks for codes within one unit of the task, namely the per-task minimum, the minimum over pairs at least $0.3$ apart, the pooled tenth percentile, the median and the fitted slope. The reference is the return of the policy under the code of the task itself, or the expert return. Six seeds, mean $\pm$ standard deviation.}
\label{tab:appthm1}
\par\vspace{3pt}{\centering\tabstyle\begin{tabular}{@{}llccccc@{}}
\toprule
Reference return & Code & $c_{\min}$ & $c_{\min}$, $|\Delta| \geq 0.3$ & $c_{q10}$ & $c_{\mathrm{med}}$ & $c_{\mathrm{fit}}$ \\
\midrule
own return & slower & \phantom{$-$}14\sd{124} & 126\sd{24} & 144\sd{6\phantom{0}} & 141\sd{6\phantom{0}} & 176\sd{3} \\
 & faster & \phantom{$-$}18\sd{61\phantom{0}} & 113\sd{26} & 132\sd{16} & 125\sd{20} & 178\sd{5} \\
 & both & $-$24\sd{103} & 102\sd{26} & 140\sd{5\phantom{0}} & 111\sd{10} & 178\sd{2} \\
\addlinespace
expert & slower & \phantom{$-$}96\sd{31\phantom{0}} & 144\sd{19} & 166\sd{8\phantom{0}} & 165\sd{9\phantom{0}} & 181\sd{3} \\
 & faster & \phantom{$-$}94\sd{28\phantom{0}} & 135\sd{16} & 157\sd{12} & 155\sd{13} & 184\sd{5} \\
 & both & \phantom{$-$}75\sd{19\phantom{0}} & 127\sd{16} & 162\sd{4\phantom{0}} & 144\sd{9\phantom{0}} & 184\sd{2} \\
\bottomrule
\end{tabular}\par}
\end{table}

\begin{table}[!ht]
\caption{\textbf{The slack of the estimate of Prompt-DT beyond the hull.} The slack $\delta_{\mathrm{out}}$ is the band mean $\hat\theta$ minus the hull edge in m/s, positive outward, $d$ is the distance of the band from the hull and $\rho = \delta_{\mathrm{out}}/d$. Each slack is given as its mean and standard deviation over six seeds and as its largest seed value.}
\label{tab:appthm1slack}
\par\vspace{3pt}{\centering\tabstylesmall\begin{tabular}{@{}llcccccc@{}}
\toprule
 &  &  &  & \multicolumn{2}{c}{$\delta_{\mathrm{out}}$} & \multicolumn{2}{c}{$\rho$} \\
\cmidrule(lr){5-6}\cmidrule(lr){7-8}
Readout & Held-out band & $d$ & $\hat\theta$ & mean & seed max. & mean & seed max. \\
\midrule
probe, first step & far, below & 0.8 & 1.08\sd{0.08} & \phantom{$-$}0.02\sd{0.08} & \phantom{$-$}0.15 & \phantom{$-$}0.03\sd{0.10} & \phantom{$-$}0.19 \\
 & near, below & 0.3 & 1.08\sd{0.06} & \phantom{$-$}0.02\sd{0.06} & \phantom{$-$}0.11 & \phantom{$-$}0.06\sd{0.21} & \phantom{$-$}0.38 \\
 & near, above & 0.3 & 2.98\sd{0.05} & $-$0.02\sd{0.05} & \phantom{$-$}0.05 & $-$0.08\sd{0.17} & \phantom{$-$}0.18 \\
 & far, above & 0.8 & 3.10\sd{0.07} & \phantom{$-$}0.10\sd{0.07} & \phantom{$-$}0.22 & \phantom{$-$}0.13\sd{0.09} & \phantom{$-$}0.27 \\
\addlinespace
probe, first five steps & far, below & 0.8 & 1.06\sd{0.06} & \phantom{$-$}0.04\sd{0.06} & \phantom{$-$}0.12 & \phantom{$-$}0.05\sd{0.07} & \phantom{$-$}0.15 \\
 & near, below & 0.3 & 1.09\sd{0.03} & \phantom{$-$}0.01\sd{0.03} & \phantom{$-$}0.05 & \phantom{$-$}0.05\sd{0.10} & \phantom{$-$}0.17 \\
\bottomrule
\end{tabular}\par}
\end{table}

\begin{table}[!ht]
\caption{\textbf{The bound of Theorem~\ref{thm:confinement-main} against the measured return loss of Prompt-DT.} The bound is $c \max\{0, d - \delta_{\mathrm{out}}\}$ with $c_{\mathrm{med}}$ or $c_{q10}$ and the first-step or teacher-forced slack. The last two columns give the first bound divided by the measured loss and the sharpness that Prompt-DT itself implies. Six seeds, mean $\pm$ standard deviation. The standard deviation is the population value across seeds, as in every other table.}
\label{tab:appthm1bound}
\par\vspace{3pt}{\centering\tabstyle\begin{tabular}{@{}llcccccc@{}}
\toprule
 &  &  & \multicolumn{3}{c}{bound $c \max\{0, d - \delta_{\mathrm{out}}\}$} &  &  \\
\cmidrule(lr){4-6}
Band & Code & \hdtwo{Measured}{return loss} & \hdtwo{$c_{\mathrm{med}}$,}{first step} & \hdtwo{$c_{\mathrm{med}}$,}{teacher-forced} & \hdtwo{$c_{q10}$,}{first step} & \hdtwo{Bound over}{measured} & \hdtwo{Implied}{$c$} \\
\midrule
far band below & faster & 169\sd{12} & 93\sd{14} & 98\sd{19} & \phantom{0}99\sd{12} & 0.55 & 224 \\
near band below & faster & \phantom{0}69\sd{5\phantom{0}} & 33\sd{7\phantom{0}} & 37\sd{7\phantom{0}} & \phantom{0}35\sd{4\phantom{0}} & 0.47 & 262 \\
near band above & slower & \phantom{0}63\sd{2\phantom{0}} & 41\sd{3\phantom{0}} & 38\sd{3\phantom{0}} & \phantom{0}42\sd{2\phantom{0}} & 0.65 & 218 \\
far band above & slower & 137\sd{4\phantom{0}} & 98\sd{7\phantom{0}} & 91\sd{6\phantom{0}} & 100\sd{4\phantom{0}} & 0.71 & 197 \\
\bottomrule
\end{tabular}\par}
\end{table}

\subsection{Self-context agents}
\label{app:selfcontext}

\begin{table}[!ht]
\caption{\textbf{Self-context agents on HalfCheetah-Vel.} Achieved speed averaged over the last five of ten episodes, read against the agents' own hull, and Prompt-DT is read against its own hull. Standing trials are the fraction of in-hull trials whose steady speed stays below the threshold given in the text. The last two columns keep only the trials at or above that threshold, a filter chosen after the results. Six seeds, mean $\pm$ standard deviation.}
\label{tab:appselfcontext}
\par\vspace{3pt}{\centering\tabstyle\begin{tabular}{@{}lcccccc@{}}
\toprule
 & \multicolumn{4}{c}{all trials} & \multicolumn{2}{c}{moving trials} \\
\cmidrule(lr){2-5}\cmidrule(lr){6-7}
Agent & \hdtwo{slope}{inside} & \hdtwo{pooled}{gain} & \hdtwo{training}{return} & \hdtwo{standing}{trials} & \hdtwo{slope}{inside} & \hdtwo{pooled}{gain} \\
\midrule
AD & 0.91\sd{0.29} & $-$0.56\sd{0.46} & $-$124\sd{43} & 0.20\sd{0.11} & 0.90\sd{0.07} & $-$0.36\sd{0.18} \\
AD, mixture of experts & 1.17\sd{0.33} & $-$0.32\sd{0.54} & \phantom{0}$-$94\sd{52} & 0.16\sd{0.15} & 0.99\sd{0.14} & $-$0.15\sd{0.08} \\
DPT & 0.49\sd{0.35} & $-$1.16\sd{0.22} & \phantom{0}$-$72\sd{26} & 0.00\sd{0.00} & 0.49\sd{0.35} & $-$1.16\sd{0.22} \\
DPT, mixture of experts & 0.73\sd{0.13} & $-$0.99\sd{0.16} & \phantom{0}$-$56\sd{12} & 0.00\sd{0.00} & 0.73\sd{0.13} & $-$0.99\sd{0.16} \\
Prompt-DT (reference) & 1.01\sd{0.01} & $-$0.08\sd{0.05} & \phantom{0}$-$28\sd{1\phantom{0}} & \hsna & \hsna & \hsna \\
\bottomrule
\end{tabular}\par}
\end{table}

Algorithm Distillation (AD) \citep{laskin2022ad} and the Decision-Pretrained Transformer (DPT) \citep{lee2023dpt} condition on episodes they collect in the test task itself, a third way of supplying context.
We read standard implementations of both and their mixture-of-experts variants \citep{t2mir2025}, six seeds each, trained on the learning histories of the same per-task SAC runs as our offline data.
Their training uses fifteen of our twenty training speeds, so we read them against their own hull of $[1.1, 2.9]$ m/s and leave the task at $3.0$ m/s out of every slope and gain.
These agents stand outside the protocol of Section~\ref{sec:setting}. We did not apply the eligibility test to them and do not grade their gains with the cutoffs.
Each task runs from an empty context for ten trials of ten episodes, five trials for the mixture-of-experts variants, and the readout is the achieved speed averaged over the last five episodes.
Even inside their hull these agents follow the target less reliably than Prompt-DT, so what they do beyond it is not evidence of saturation (Table~\ref{tab:appselfcontext}).
Their pooled gain is negative for every agent. The AD agents also stand still in part of their trials, and a standing trial moves the near-band mean below the hull toward the slow targets for a reason unrelated to the target.
After seeing these standing trials we chose a post hoc filter that keeps trials with a steady speed of at least $0.2$ m/s. On the trials it keeps, both AD agents follow the target inside the hull and stop at or inside both edges.
Because the filter was chosen after the results, its columns describe the moving trials and do not replace the unfiltered readout.

\section{Reproducibility}
\label{app:repro}

\paragraph{Public repository.}
The repository at \repourl{} holds the code of every agent and variant, the environments of the fourteen families, the readouts, the aggregators, and the scripts that write the generated tables and draw the figures.
It also holds the aggregate result files those scripts read, with a checksum list. Two tests complete it, the model test and a smoke test that trains Prompt-DT and mini-DPT on a small synthetic family and runs the teacher-forced replay and the probe.
A driver script, \texttt{reproduce.py}, regenerates every generated table, every figure and the numbers of Appendix~\ref{app:selfcontext} on a CPU, without a checkpoint or a dataset, and compares each output with the expected file shipped with it.
The \texttt{README.md} maps every generated table to the result file it reads.

\paragraph{Released with the paper.}
We will release the checkpoints with their run configurations and training logs and the converted offline datasets with their manifests and prompt banks at \repourl. The release also holds the per-task SAC experts, the logged rollouts with hidden states and the rollout code of the self-context agents.
Each run directory keeps the configuration it was launched with, so a hyperparameter in Appendix~\ref{app:arms} can be checked against the run itself.

\paragraph{Tracing a number.}
Every measurement is identified by its family, architecture, variant, protocol and band, and the aggregate files are organized by the same keys.
Slopes and band means are computed once by the aggregators, and the table steps only transcribe them.
The script \texttt{make\_tables\_rev.py} rereads every printed value through a second code path, and \texttt{make\_figures\_rev.py} checks its inputs and the values it draws against a reference file of the paper's numbers. Either script stops on a mismatch.

\end{document}